%% file: main.tex
\documentclass[10pt,twocolumn,letterpaper]{article}
\usepackage[pagenumbers]{cvpr}
\input{preamble}
\definecolor{cvprblue}{rgb}{0.21,0.49,0.74}
\usepackage[breaklinks,colorlinks,allcolors=cvprblue]{hyperref}
\title{Revisiting Rotary Frequencies for Multi-View Attention}
\author{Tianhan Xu$^{1}$\qquad Tatsuya Harada$^{1,2}$\\
$^{1}$The University of Tokyo\qquad $^{2}$RIKEN}
\begin{document}
\maketitle
\input{sec/0_abstract}
\input{sec/1_intro}
\input{sec/2_background}
\input{sec/3_lattice}
\input{sec/4_continuous}
\input{sec/5_setup}
\input{sec/6_results}
\input{sec/7_discussion}
\input{sec/8_conclusion}
\section*{Acknowledgments}
This work was partially supported by JST Moonshot R\&D Grant Number JPMJPS2011 and by the New Energy and Industrial Technology Development Organization (NEDO) under project JPNP26007.
{\small
\bibliographystyle{ieeenat_fullname}
\bibliography{main}
}
\appendix
\crefalias{section}{appendix}\crefalias{subsection}{appendix}
\input{sec/S_supplement}

\end{document}

%% file: preamble.tex
\usepackage[T1]{fontenc}
\usepackage{amsmath,amssymb,amsthm}
\usepackage{graphicx,booktabs,multirow,array}
\usepackage{xcolor}
\usepackage{tikz}\usetikzlibrary{calc}  %
\usepackage{microtype}
\usepackage{placeins}
\usepackage{enumitem}
\setlist{nosep,leftmargin=*}

\newcommand{\px}{\,\text{px}}
\newcommand{\dB}{\,\text{dB}}

\usepackage{needspace}
\AtEndPreamble{\crefname{appendix}{Appendix}{Appendices}\Crefname{appendix}{Appendix}{Appendices}\crefname{figure}{Fig.}{Figs.}\Crefname{figure}{Fig.}{Figs.}\crefname{table}{Tab.}{Tabs.}\Crefname{table}{Tab.}{Tabs.}\crefname{section}{Sec.}{Secs.}\Crefname{section}{Sec.}{Secs.}\crefname{subsection}{Sec.}{Secs.}\Crefname{subsection}{Sec.}{Secs.}\crefname{equation}{Eq.}{Eqs.}\Crefname{equation}{Eq.}{Eqs.}}

%% file: sec/0_abstract.tex
\begin{abstract}
Incorporating camera geometry into multi-view attention makes spatial relationships between image patches explicit.
Recent projection-based positional encodings use camera geometry and depth hypotheses to project patch positions from one view into another, then encode their positions with rotary positional encoding (RoPE).
However, the rotary frequency settings used by these encodings are largely inherited from standard 2D image RoPE.
On a regular 2D patch grid, relative offsets are integer multiples of the patch spacing, whereas cross-view projections generally fall between patch centers.
We investigate whether frequency choices suited to the patch grid remain appropriate for these continuous positions.
Our analysis shows that frequencies producing identical rotary patterns on the grid can behave differently between patch centers.
Guided by this distinction, we combine coarse and fine rotary frequencies to better encode continuous cross-view positions, without changing the model architecture.
Controlled experiments link the performance gain to geometrically meaningful continuous projections, and test-time interventions show that the fine-frequency rotations mainly affect the features transferred between views.
The configuration improves novel view synthesis and transformer-based depth estimation, while its benefits vary across datasets and architectures.
These findings suggest that rotary frequency selection is a simple and practical design choice for multi-view attention.
\end{abstract}

%% file: sec/1_intro.tex
\section{Introduction}
\label{sec:intro}

\begin{figure}[t]
\centering
\includegraphics[width=\linewidth]{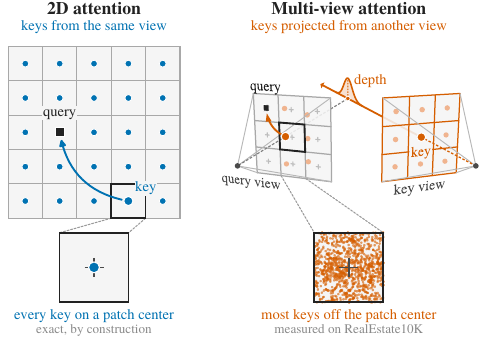}
\caption{\textbf{From patch grids to continuous cross-view positions.}
\textbf{Left:} In standard 2D image attention, patch tokens lie on a regular grid. The same grid structure applies within multi-view attention when the query and key patches come from the same camera view.
\textbf{Right:} For patches from different cameras, depth hypotheses and camera geometry project the key into the query image, where its position generally falls between patch centers.
\textbf{Bottom:} Offsets from the nearest patch center. Grid-aligned positions have zero offset, while cross-view projections spread across the patch interior. These within-patch offsets motivate exploring finer rotary frequencies.}
\label{fig:teaser}
\end{figure}

Multi-view attention combines observations from different cameras for tasks such as depth estimation and novel view synthesis~\cite{prope,rayrope,urope}.
A central challenge is to relate image patches across views: since each image has its own coordinate system, patch coordinates alone do not describe their geometric relationships across cameras.
Camera-aware positional encodings~\cite{gta,prope,rayrope,urope,worldrope} introduce camera geometry into attention, allowing interactions between patches to depend on both their visual content and their spatial relationships.

Recent projection-based encodings~\cite{rayrope,urope,worldrope} use camera geometry and depth hypotheses to project a patch's position from one view into another.
They encode the resulting coordinates with rotary positional encoding (RoPE)~\cite{rope}, whose frequencies determine how rapidly feature rotations change with position.
Within an image, patch centers lie on a regular grid, and their relative offsets are integer multiples of the patch spacing; this also holds within multi-view attention when both patches come from the same camera view.
Cross-view projection removes this integer-grid restriction, as a projected key can fall between query-view patch centers (\cref{fig:teaser}).
Yet these projection-based encodings largely inherit their rotary frequencies from standard 2D image RoPE, whose shortest periods span several patches.
This raises the question: \emph{do frequency choices suited to patch-grid positions remain appropriate for continuous cross-view positions?}

Our central observation concerns aliasing.
On the patch grid, a sufficiently fine rotary frequency is equivalent to a coarser one and adds no new positional pattern, but the two differ between patch centers.
Fine frequencies that are redundant on the grid can therefore encode continuous cross-view positions.
Guided by this insight, we introduce a configuration combining coarser frequencies with fine \emph{patch harmonics}, whose periods are integer subdivisions of the patch spacing.
These fine bands have identity relative rotations at integer-patch offsets and varying rotations between them.

We study this design mainly with the projection-based encoding WorldRoPE~\cite{worldrope} and extend it to other camera-aware encodings.
Controlled training experiments link its benefit to geometrically meaningful continuous projections: the gain disappears when projected positions are snapped to the patch grid or their within-patch offsets are randomized.
Test-time interventions further show that WorldRoPE relies on fine-frequency rotations primarily during feature transfer.
Evaluations on novel view synthesis and depth estimation demonstrate benefits beyond a particular output task, while comparisons across datasets and architectures characterize where those benefits are limited.

Our contributions are:
\begin{itemize}
\item We identify how moving from patch-grid offsets to continuous cross-view positions changes rotary encoding: differences between frequencies that aliasing hides on the grid become distinguishable between patch centers.
\item We introduce a simple frequency design that combines coarse and fine frequencies to better encode continuous cross-view positions, without changing the model architecture.
\item We provide controlled training experiments, interventions on the trained model, and cross-task evaluations to establish the configuration's benefits and examine how fine frequencies are used.
\end{itemize}

%% file: sec/2_background.tex
\section{Background and related work}
\label{sec:background}

\begingroup
\subsection{Attention and 2D RoPE}
\label{sec:background-rope}
Attention combines information from input tokens through a weighted sum of value features~\cite{attention}.
Linear projections of token features $\mathbf f_i$ produce queries $\mathbf q_i$, keys $\mathbf k_i$, and values $\mathbf v_i$.
For one attention head with query--key dimension $d$,
\begin{equation}
a_{ik}=\operatorname{softmax}_{k}\!\left(\frac{\mathbf q_i^\top\mathbf k_k}{\sqrt d}\right),
\qquad \mathbf o_i=\sum_k a_{ik}\mathbf v_k.
\label{eq:attention}
\end{equation}
Here, $a_{ik}$ is the attention weight from query $i$ to key $k$, and $\mathbf o_i$ is the aggregated output for query token $i$.
Queries and keys determine the weights, while values carry the information being aggregated.
To include position, a common approach adds an absolute positional encoding $\mathbf p(x_i)$ to each token feature before these projections, where $x_i$ is the token's position~\cite{attention}.
Since attention combines information from different tokens, their relative positions are also important~\cite{relative_position}.
Rotary positional encoding (RoPE) makes these relationships explicit by rotating queries and keys according to their positions~\cite{rope}.

Specifically, RoPE groups query and key channels into pairs.
Each pair $j$ uses a frequency $\omega_j$, and moving by an offset $\Delta x$ thus changes its rotation angle by $\omega_j\Delta x$.
Different frequencies therefore make the rotations change at different rates with position.
For a pair $(a_j,b_j)$, rotation uses sine and cosine; writing the pair as $z_j=a_j+i b_j$ gives the compact form $z_j\mapsto e^{i\omega_jx}z_j$.

Rotating both queries and keys makes their interaction depend only on their relative position.
Writing channel pair $j$ of the query and key before rotation as complex numbers $q_{i,j}$ and $k_{k,j}$, the pair's contribution to the query--key product $\mathbf q_i^\top\mathbf k_k$ in \cref{eq:attention} is
\begin{equation}
\ell_{ik,j}=\mathrm{Re}\big[q_{i,j}\,\overline{k_{k,j}}\;e^{-i\omega_j(x_k-x_i)}\big],
\label{eq:logit}
\end{equation}
where $\overline{\,\cdot\,}$ denotes complex conjugation.
The content term $q_{i,j}\overline{k_{k,j}}$ is rotated by the angle $\omega_j(x_k-x_i)$, which depends only on the offset $x_k-x_i$.
Each frequency thus contributes a positional pattern $e^{-i\omega_j\Delta x}$ over offsets $\Delta x$; \cref{sec:lattice} examines how these patterns behave at grid and continuous offsets.

For images, rotation angles depend on the horizontal and vertical coordinates of patch tokens.
Such 2D RoPE formulations are used in vision transformers for visual recognition~\cite{ropevit,dinov3} and image and video generation~\cite{harope,pma}.

\par
\endgroup

\begingroup
\subsection{Camera-aware rotary encodings}
\label{sec:background-camera}
Image coordinates locate patches within each view, but do not describe their geometric relationships across cameras.
A common way to include camera information is to encode RGB jointly with a ray map~\cite{lvsm}.
When the rays are expressed in world coordinates, this representation depends on the chosen global frame, much like an absolute positional encoding~\cite{prope}.
Relative camera encodings instead describe relationships between views that remain unchanged when the world frame is rotated or translated, yielding $SE(3)$ invariance~\cite{gta,prope,rayrope}.

GTA transforms features using relative camera poses~\cite{gta}; PRoPE incorporates camera intrinsics through relative projective transformations~\cite{prope}; HRoPE uses per-patch plane-induced homographies~\cite{hrope}.
Their geometric matrix components do not directly provide the independently chosen rotary frequencies used by standard RoPE~\cite{rayrope,hrope}.

Ray-based methods first construct image coordinates at which standard multi-frequency RoPE can be applied.
A depth hypothesis identifies a candidate 3D point along a key patch's camera ray.
Projecting this point into the query image expresses the key's position in the same image coordinate system as the query.
These methods differ in their depth hypotheses and treatment of uncertainty: RayRoPE predicts depth and uncertainty and computes the expected rotary encoding~\cite{rayrope}; WorldRoPE averages over projected Gaussian primitives representing plausible depths and patch extent~\cite{worldrope}; URoPE uses fixed depth anchors~\cite{urope}.

The resulting image-plane coordinates have two cases.
In \emph{same-view attention}, the query and key come from the same camera.
Projecting the key's ray back into this image returns its original patch coordinate, and the relative image-plane rotations thus reduce to those of standard 2D RoPE (\cref{fig:teaser}, left).
In \emph{cross-view attention}, the key is projected from another camera and generally falls between query-view patch centers (\cref{fig:teaser}, right).

\paragraph{Q/K and V/O rotations.}
The projected coordinates used to compute RoPE can affect both attention weights and the features being aggregated.
Standard RoPE rotates queries and keys to modify their interaction.
GTA additionally transforms values and outputs, a construction widely adopted by subsequent camera-aware positional encodings~\cite{gta,prope,rayrope,worldrope}.
For rotary encodings, each value is rotated before aggregation, and the output receives the inverse query rotation.
For a single projected position along one image axis, this gives
\begin{equation}
o_{i,j}=\sum_k a_{ik}\;e^{i\omega_j(x_k-x_i)}\;v_{k,j}.
\label{eq:vo}
\end{equation}
Here, $x_i$ is the query coordinate, $x_k$ is the key coordinate expressed in the query image, and $v_{k,j}$ and $o_{i,j}$ denote complex channel pairs.
We distinguish \emph{Q/K rotations}, which affect attention weights, from \emph{V/O rotations}, which affect feature transfer.
The latter make the aggregated features depend on relative position even when the attention weights are fixed.
DPPE similarly examines the distinct roles of Q/K and V/O in camera-aware attention~\cite{dppe}.

\par
\endgroup
\begingroup
\subsection{Frequency selection in positional encoding}
The choice of RoPE frequencies has been studied in language models for its effects on attention patterns and length generalization~\cite{round_rope,fope}.
Resonance RoPE rounds periods to integer token spans for length generalization~\cite{resonance_rope}.
For images, RoPE-ViT studies axial and learnable mixed two-dimensional frequencies~\cite{ropevit}.
In visual generation, HARoPE adapts frequency allocation across attention heads~\cite{harope}, while PMA adjusts positional mappings for attention between tokens at different resolutions~\cite{pma}.
PE-Field introduces depth-aware and hierarchical positional encodings for sub-patch control in diffusion models~\cite{pefield}.
We study rotary frequency selection for continuous cross-view positions in multi-view attention.
\par
\endgroup

%% file: sec/3_lattice.tex
\section{From patch grids to projected positions}
\label{sec:lattice}

We examine why cross-view projection motivates revisiting the rotary frequencies used on 2D image grids.
Consider the relative offset $\Delta_x$ along one image axis.
RoPE evaluates $\cos(\omega_j\Delta_x)$ and $\sin(\omega_j\Delta_x)$, where $\Delta_x$ is measured in \emph{pixels} and $\omega_j$ in \emph{radians per pixel}.
The period $p_j=2\pi/|\omega_j|$ is the displacement that produces one full turn; shorter periods therefore give faster changes with position.

\begin{figure}[t]
\centering
\includegraphics[width=\linewidth]{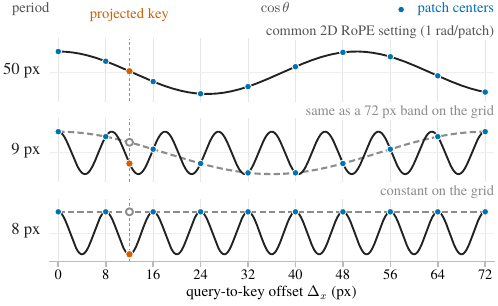}
\caption{\textbf{Rotary patterns at grid and projected offsets.}
One-dimensional illustration along one image axis of 2D RoPE.
Curves show $\cos(\omega\Delta_x)$; blue dots mark 8\px{} grid offsets.
\textbf{Top:} the common 1\,rad/patch setting.
\textbf{Middle:} the 9 and 72\px{} curves have identical grid samples.
\textbf{Bottom:} grid samples are constant for an 8\px{} period.
At a projected offset of 12\px{} (orange), the fine bands differ from their grid equivalents (hollow markers).
Full sine/cosine rotation equivalences, including the slower rotation's direction, are given in \cref{sup:sec:rotations}.}
\label{fig:rope-rotation}
\end{figure}

\paragraph{Why the patch grid matters for frequency choice.}
In standard 2D attention, relative offsets along each axis are integer multiples of the patch spacing $P$.
With 8\px{} patches, for example, RoPE is evaluated at offsets of 0, 8, 16\px, and so on.
A common choice for the finest frequency is 1\,rad/patch~\cite{ropevit}, corresponding to $\omega=1/8$ radians per pixel and a period of approximately 50\px.
Although relatively coarse in pixels, this frequency changes the rotation by one radian between neighboring patches (\cref{fig:rope-rotation}, top).
The same image-plane grid structure applies within multi-view attention when the query and key patches come from the same camera view (\cref{fig:teaser}, left).

A finer rotary frequency does not necessarily provide a new positional pattern at these grid offsets.
In \cref{fig:rope-rotation}, middle, the 9\px{} cosine curve oscillates much faster than the 72\px{} curve, yet their values agree at every grid sample.
This illustrates \emph{aliasing}: sampling only on a grid can hide differences between continuous frequencies~\cite{shannon_sampling}.
A particularly simple case occurs when the patch spacing is an integer multiple of the rotary period.
An 8\px{} period completes one full turn per patch, and a 4\px{} period completes two.
Every integer-patch offset therefore produces an identity relative rotation in these bands (\cref{fig:rope-rotation}, bottom).
Their feature channels still carry content, but the rotations add no distinction between grid positions.

These examples show that finer frequencies do not necessarily supply additional positional patterns on the patch grid used by 2D RoPE.

\paragraph{Why cross-view attention is different.}
As described in \cref{sec:background-camera}, a key projected from another view can fall between query-view patch centers.
RoPE is therefore also evaluated at offsets that are not integer multiples of the patch spacing.
For example, \cref{fig:rope-rotation} places a projected key at an offset of 12\px, between the 8 and 16\px{} grid positions.
The same 8\px{} band now completes one and a half turns, leaving a half-turn rotation rather than the identity obtained at grid offsets.
The orange and hollow markers also show that the illustrated frequency equivalences do not hold at this projected position.

Coarse frequencies already encode continuous offsets; finer frequencies respond more rapidly to small positional changes.
The examples above show that this fine positional variation can be hidden on the patch grid but become distinguishable between patch centers.
This motivates reconsidering fine frequencies for continuous cross-view attention.
\Cref{sec:continuous} introduces a configuration based on this distinction, and \cref{sec:results} evaluates its effectiveness.

%% file: sec/4_continuous.tex
\section{Fine frequencies for continuous attention}
\label{sec:continuous}

We introduce a RoPE frequency configuration for continuous cross-view attention.
Our goal is to add fine positional variation between patch centers while retaining variation across the patch grid.

\paragraph{Choosing fine frequencies from the patch spacing.}
\Cref{sec:lattice} shows that some fine frequencies produce identity relative rotations at integer-patch offsets, yet vary between those offsets.
We use this property to select periods that divide the patch spacing $P$ into an integer number of cycles:
\begin{equation}
p_h=\frac{P}{h},\qquad \omega_h=\frac{2\pi h}{P},\qquad h=1,2,\ldots.
\label{eq:patch-harmonics}
\end{equation}
We call these frequencies \emph{patch harmonics}.
For an 8\px{} patch spacing, their periods are 8, 4, $8/3$\px, and so on.
Each completes a whole number of turns per patch; these bands therefore add no relative-position variation on the patch grid while remaining sensitive to offsets between grid positions.

\paragraph{Combining coarse and fine frequencies.}
Patch harmonics are combined with coarser bands that provide position-dependent rotations across patches.
We illustrate the configuration using WorldRoPE~\cite{worldrope}, which has eight frequency bands per image-plane axis in its released implementation.
Its original periods are approximately
\[
[3425,\ 1874,\ 1025,\ 561,\ 307,\ 168,\ 92,\ 50]\px.
\]
The shortest period, approximately 50\px, corresponds to the common 1\,rad/patch setting discussed in \cref{sec:lattice}.

As a practical configuration under the original eight-band budget, we allocate two bands to the first patch harmonics, $h=1,2$, and six to coarser periods between 1182 and 20\px.
Consecutive coarse periods differ by a constant ratio.
The resulting periods are approximately
\[
[1182,\ 523,\ 231,\ 102,\ 45,\ 20,\ \mathbf{8},\ \mathbf{4}]\px.
\]
Besides adding the two fine bands, this configuration also redistributes the coarse periods (their contributions are separated in \cref{sup:sec:factorial}).
Only the periods change; the number of rotary channels, the transformer architecture, and the depth encoding remain the same.
We apply a similar strategy to the other encodings (\cref{sup:sec:frequencies}).

\paragraph{Note on frequency choice.}
Patch harmonics are one possible choice for the fine bands.
We select them for their identity relative rotations on the patch grid, which facilitate analysis of their effects at continuous projected positions.
In additional 10k-step experiments, replacing the 8 and 4\px{} periods with 9 and 4.5\px{} also yields a clear gain ($+0.44$\dB, compared with $+0.57$\dB) over the original frequency configuration (\cref{sup:sec:alternative-periods}).

%% file: sec/5_setup.tex
\suppressfloats[t]
\begin{figure*}[t]
\centering
\input{fig/main80k/figure}
\caption{\textbf{Qualitative comparison at 80k steps\ (RQ1).} WorldRoPE and our method (harmonic frequencies, footprint off) on RealEstate10K and zero-shot DL3DV. Selected examples show better preservation of thin structures and edges with our method. Prediction crops are shown above their error maps (brighter indicates larger error; shared scale per example), with crop PSNR.}
\label{fig:main80k}
\end{figure*}
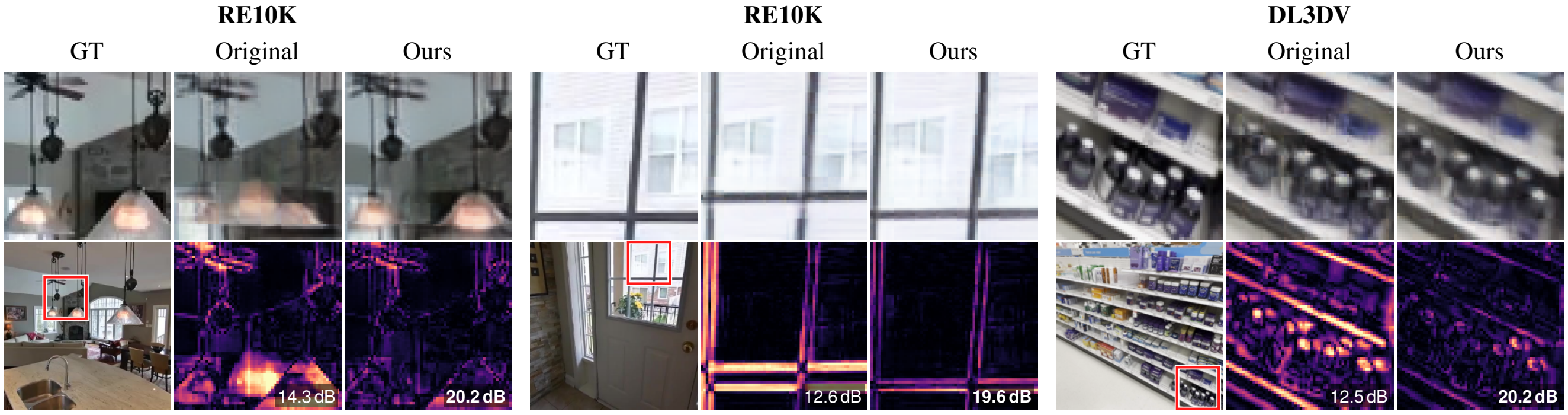

\begin{table}[t]
\input{tables/rq1_performance}
\end{table}

\begingroup
\section{Experiments}
\label{sec:setup}
\label{sec:results}

We organize our experiments around four research questions:
\begin{itemize}[leftmargin=*,itemsep=1pt,topsep=3pt]
    \item \textbf{RQ1:} Does the proposed frequency design improve performance?
    \item \textbf{RQ2:} Does the improvement depend on continuous projected positions?
    \item \textbf{RQ3:} How do fine frequencies affect multi-view attention?
    \item \textbf{RQ4:} How do these benefits vary across datasets, tasks, and architectures?
\end{itemize}

\paragraph{Datasets and metrics.}
As in prior camera-aware rotary encodings~\cite{prope,rayrope,worldrope}, our main experiments evaluate novel view synthesis on RealEstate10K~\cite{stereomag}, reporting PSNR, SSIM~\cite{ssim}, and LPIPS~\cite{lpips} on its full test set of 6,474 scenes with three targets per scene. We additionally test cross-dataset generalization on DL3DV~\cite{dl3dv} and object-centric novel view synthesis on Objaverse~\cite{objaverse}. For depth estimation, we evaluate UniMatch~\cite{unimatch} and an LVSM-based depth model (LVSM-depth) on DeMoN~\cite{demon}, reporting absolute relative error (AbsRel; lower is better).

\paragraph{Baselines and comparison protocol.}
We use WorldRoPE~\cite{worldrope} as our main testbed, comparing its original frequency configuration with the patch-harmonic configuration from \cref{sec:continuous}. WorldRoPE includes a footprint-based attenuation mechanism that averages rotary encodings over a patch's spatial extent, similar to Mip-NeRF's integrated positional encoding~\cite{mipnerf}. This averaging attenuates finer frequencies most strongly, which are precisely the frequencies our design adds to encode sub-patch offsets. In our primary frequency comparison, this attenuation is disabled in both configurations; its effect is evaluated separately in \cref{sec:rq1}. We further apply our strategy to RayRoPE~\cite{rayrope} and URoPE~\cite{urope}, and use PRoPE~\cite{prope}, which is not projection-based and keeps image positions on the patch grid, as a control.

\paragraph{Model and training.}
Our main novel view synthesis model is a 25M-parameter, LVSM-style transformer~\cite{lvsm} with 8\px{} patches, synthesizing a $256\times256$ target image from two input images. Full-schedule comparisons use 80k training steps with a batch size of 16; controlled training experiments use 10k steps with a batch size of 8 unless stated otherwise. Each configuration is trained with three seeds, and we report means and standard deviations over seeds. Task-specific training settings and depth evaluation protocols are provided in \cref{sup:sec:protocols}.
\par
\endgroup

%% file: fig/main80k/figure.tex
\providecommand{\mkdir}{fig/main80k}
\expandafter\def\csname mk-frac-d10\endcsname{26}
\expandafter\def\csname mk-frac-re10k2\endcsname{22}
\expandafter\def\csname mk-0-official\endcsname{14.3}
\expandafter\def\csname mk-0-ours\endcsname{20.2}
\expandafter\def\csname mk-0-x\endcsname{63}
\expandafter\def\csname mk-0-y\endcsname{54}
\expandafter\def\csname mk-0-set\endcsname{RE10K}
\expandafter\def\csname mk-1-official\endcsname{12.6}
\expandafter\def\csname mk-1-ours\endcsname{19.6}
\expandafter\def\csname mk-1-x\endcsname{151}
\expandafter\def\csname mk-1-y\endcsname{0}
\expandafter\def\csname mk-1-set\endcsname{RE10K}
\expandafter\def\csname mk-2-official\endcsname{12.5}
\expandafter\def\csname mk-2-ours\endcsname{20.2}
\expandafter\def\csname mk-2-x\endcsname{186}
\expandafter\def\csname mk-2-y\endcsname{192}
\expandafter\def\csname mk-2-set\endcsname{DL3DV}
\definecolor{mkbox}{HTML}{FF1A1A}
\begingroup
\pgfmathsetlengthmacro{\mg}{1.1pt}%
\pgfmathsetlengthmacro{\mG}{6pt}%
\pgfmathsetlengthmacro{\mt}{(\linewidth - 6*\mg - 2*\mG - 1.2pt) / 9}%
\pgfmathsetlengthmacro{\mb}{3*\mt + 2*\mg + \mG}%
\def\mkblock#1#2{%
  \pgfmathsetlengthmacro{\bx}{#2}%
  \pgfmathsetlengthmacro{\yy}{-\mt - \mg}%
  \node[lab, anchor=south, inner sep=1pt] at ($(\bx, 13pt) + (1.5*\mt + \mg, 0)$) {\textbf{\csname mk-#1-set\endcsname}};
  \foreach \i/\t in {0/GT, 1/Original, 2/Ours}
    \node[lab, anchor=south, inner sep=1pt] at ($(\bx, 1.5pt) + (\i*\mt + \i*\mg + .5*\mt, 0)$) {\t};
  \node[anchor=north west, inner sep=0] at (\bx, 0) {\includegraphics[width=\mt, height=\mt]{\mkdir/tiles/r#1_gt}};
  \node[anchor=north west, inner sep=0] at (\bx, \yy) {\includegraphics[width=\mt, height=\mt]{\mkdir/tiles/r#1_full}};
  \foreach \bc/\bw in {white/1.5pt, mkbox/.8pt}
    \draw[\bc, line width=\bw] ($(\bx, \yy) + (\csname mk-#1-x\endcsname/256*\mt, -\csname mk-#1-y\endcsname/256*\mt)$)
      rectangle ++(.25*\mt, -.25*\mt);
  \foreach \c/\i/\f in {official/1/\relax, ours/2/\bfseries} {
    \pgfmathsetlengthmacro{\cx}{\bx + \i*\mt + \i*\mg}%
    \node[anchor=north west, inner sep=0] at (\cx, 0) {\includegraphics[width=\mt, height=\mt]{\mkdir/tiles/r#1_\c}};
    \node[anchor=north west, inner sep=0] at (\cx, \yy) {\includegraphics[width=\mt, height=\mt]{\mkdir/tiles/r#1_\c_err}};
    \node[anchor=south east, inner sep=.8pt, text height=1.1ex, text depth=.1ex, font=\fontsize{5.5}{6}\selectfont\sffamily\f,
          text=white, fill=black, fill opacity=.55, text opacity=1] at ($(\cx, \yy) + (\mt, -\mt) + (-.6pt, .6pt)$)
          {\csname mk-#1-\c\endcsname\,dB};
  }
}
\begin{tikzpicture}[font=\footnotesize, lab/.style={text height=1.5ex, text depth=.25ex}]
  \mkblock{0}{0pt}
  \mkblock{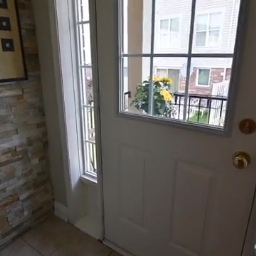}{\mb}
  \mkblock{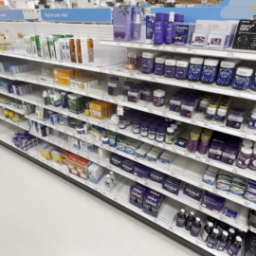}{2*\mb}
\end{tikzpicture}%
\endgroup

%% file: tables/rq1_performance.tex
\begingroup
\captionsetup{type=table,skip=4pt}
\caption{\textbf{Main performance results (RQ1).}
Original and Ours use the original and patch-harmonic frequencies, respectively.
Values are three-seed means; subscripts indicate standard deviations.
For WorldRoPE, footprint attenuation (\emph{fp.}) is on for Original and off for Ours unless specified. The periods of each configuration are listed in \cref{sup:tab:frequencies}.}
\label{tab:rq1-performance}
\label{tab:wr80k}
\label{tab:main80k}
\label{tab:family-harm}
\centering
\small
\setlength{\tabcolsep}{2pt}
\renewcommand{\arraystretch}{1.04}
\definecolor{rqcontrolgray}{gray}{0.55}
\newcommand{\rqgray}[1]{\textcolor{rqcontrolgray}{#1}}
\newcommand{\rqstat}[2]{\ensuremath{#1_{\pm #2}}}
\begin{tabular*}{\linewidth}{@{\extracolsep{\fill}}llccc@{}}
\toprule
Encoding & Freq. & PSNR$\uparrow$ & SSIM$\uparrow$ & LPIPS$\downarrow$ \\
\midrule
\multicolumn{5}{@{}l}{\textit{(a) WorldRoPE --- 80k steps}} \\
\addlinespace[1pt]
\multicolumn{2}{@{}l}{Original} & \rqstat{26.69}{.09} & \rqstat{.8444}{.0019} & \rqstat{.0732}{.0010} \\
\multicolumn{2}{@{}l}{Original (fp.\ off)} & \rqstat{26.69}{.08} & \rqstat{.8443}{.0018} & \rqstat{.0732}{.0008} \\
\multicolumn{2}{@{}l}{Ours (fp.\ on)} & \rqstat{26.78}{.01} & \rqstat{.8472}{.0001} & \rqstat{.0733}{.0001} \\
\multicolumn{2}{@{}l}{Ours} & \rqstat{\mathbf{26.94}}{.02} & \rqstat{\mathbf{.8513}}{.0005} & \rqstat{\mathbf{.0704}}{.0004} \\
\midrule
\multicolumn{5}{@{}l}{\textit{(b) Encoding families --- 80k steps}} \\
\addlinespace[1pt]
\multirow{2}{*}{\rqgray{\shortstack[l]{PRoPE\\[-1pt]{\scriptsize (grid only)}}}} & \rqgray{Original} & \rqgray{\rqstat{25.59}{.04}} & \rqgray{\rqstat{.8162}{.0008}} & \rqgray{\rqstat{.0882}{.0006}} \\
 & \rqgray{Ours} & \rqgray{\rqstat{25.63}{.04}} & \rqgray{\rqstat{.8175}{.0011}} & \rqgray{\rqstat{.0875}{.0011}} \\
\addlinespace[2pt]
\multirow{2}{*}{\shortstack[l]{RayRoPE\\[-1pt]{\scriptsize (1 ray)}}} & Original & \rqstat{26.49}{.03} & \rqstat{.8394}{.0008} & \rqstat{.0770}{.0009} \\
 & Ours & \rqstat{\mathbf{26.62}}{.02} & \rqstat{\mathbf{.8435}}{.0006} & \rqstat{\mathbf{.0754}}{.0007} \\
\addlinespace[2pt]
\multirow{2}{*}{URoPE} & Original & \rqstat{26.35}{.02} & \rqstat{.8361}{.0006} & \rqstat{.0771}{.0009} \\
 & Ours & \rqstat{26.36}{.02} & \rqstat{.8355}{.0003} & \rqstat{.0779}{.0005} \\
\bottomrule
\end{tabular*}
\par\vspace{2pt}
\noindent\begin{minipage}{\linewidth}
\footnotesize\color{rqcontrolgray}
\microtypesetup{protrusion=false}
PRoPE uses grid positions, where patch harmonics add no relative-position information. Thus, similar performance is expected.
\end{minipage}
\endgroup

%% file: sec/6_results.tex
\begingroup
\subsection{Performance gains (RQ1)}
\label{sec:results-footprint}
\label{sec:results-family}
\label{sec:rq1}

\paragraph{WorldRoPE.}
All results in \cref{tab:rq1-performance} follow the standard 80k-step LVSM benchmark protocol~\cite{worldrope}. With footprint attenuation disabled in both configurations, changing only the frequencies increases mean PSNR from 26.69 to 26.94\dB{} ($+0.25$\dB) across three seeds. All three seeds improve, with higher mean SSIM and lower LPIPS. This also exceeds the 26.75\dB{} reported by WorldRoPE~\cite{worldrope}.

With footprint attenuation enabled in both configurations, the frequency replacement also improves PSNR, from 26.69 to 26.78\dB. Disabling attenuation increases the harmonic configuration's PSNR by a further 0.16\dB, while leaving the original configuration nearly unchanged. \Cref{fig:main80k} compares the default WorldRoPE configuration with ours and illustrates improvements in thin structures and edge placement.

\paragraph{Other encodings.}
{\widowpenalty10000
The harmonic configuration improves RayRoPE by 0.13\dB{} in mean PSNR, with higher SSIM and lower LPIPS in every seed, while URoPE changes little ($+0.01$\dB; \cref{tab:rq1-performance}(b)), possibly because it places keys at a few fixed depths rather than at a predicted depth, which limits the positional precision that fine bands require (\cref{sup:sec:family80k}). PRoPE also changes little ($+0.04$\dB), consistent with its grid-based image positions, where patch harmonics add no relative-position information.
\par}

\par
\endgroup

\begin{figure}[t]
\centering
\input{fig/qual2d3d/figure}
\caption{\textbf{Fine frequencies improve detail under continuous projection, with little difference after snapping (RQ2).} Crops appear above error maps (shared scale), with crop PSNR.}
\label{fig:qual2d3d}
\end{figure}
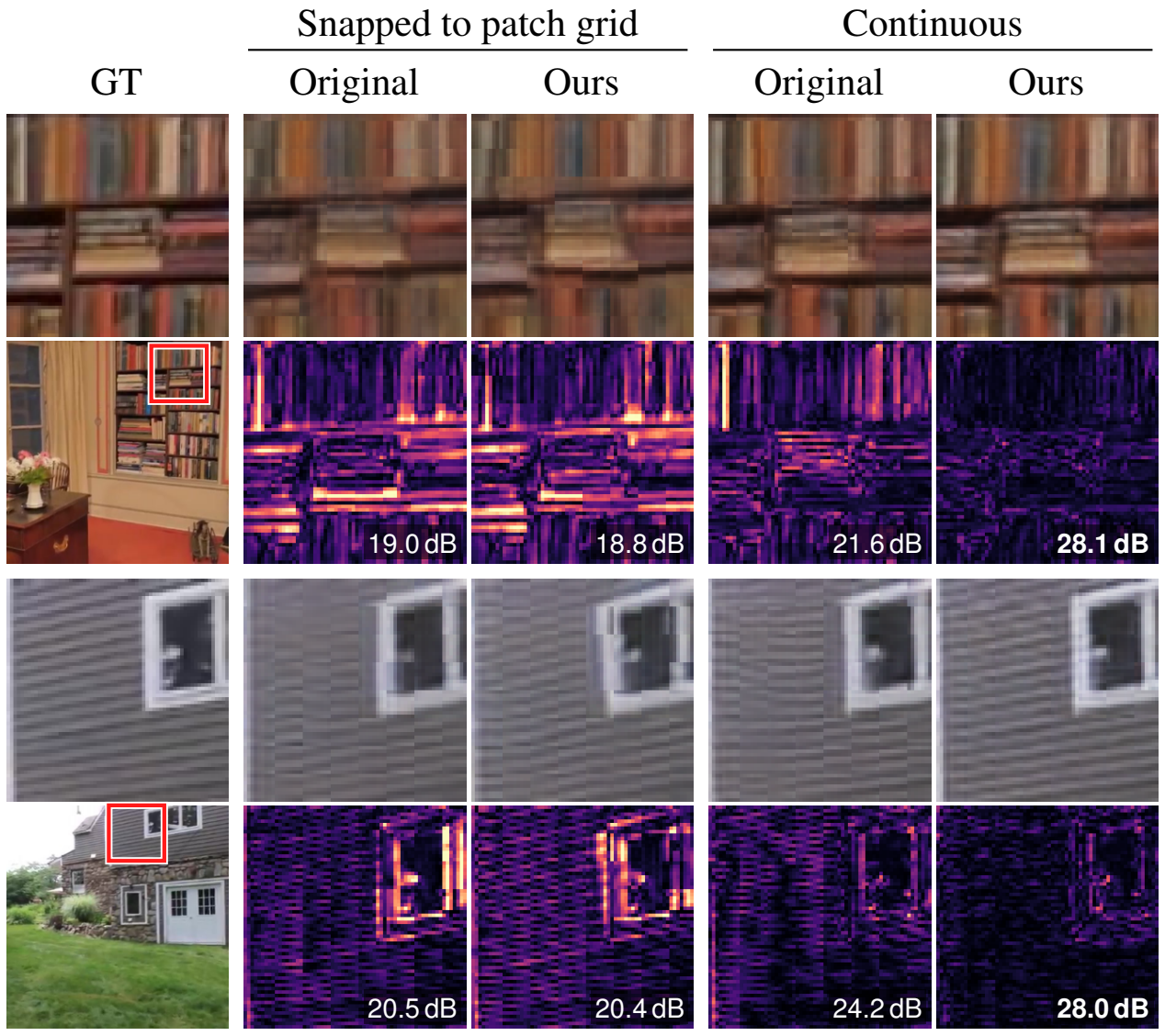

\begingroup
\subsection{Continuous projected positions (RQ2)}
\label{sec:results-snap}
\label{sec:results-harm}
\label{sec:rq2}

We test whether the RQ1 gains depend on continuous projected positions and how they vary with the rotary frequency range.

\paragraph{Controlling projected positions.}
If the gain comes from where projected keys fall between patch centers, it should disappear when keys are snapped to patch centers or their within-patch offsets are randomized. We test this with WorldRoPE, changing only the projected key positions used by RoPE, and train both frequency configurations for 10k steps under each setting (details in \cref{sup:sec:position-controls}).

\begin{table}[t]
\input{tables/rq2_coordinates}
\end{table}

\paragraph{Snapping to the patch grid.}
With continuous projection, the harmonic configuration improves PSNR by 0.57\dB{} over the original configuration. After snapping projected positions to patch centers, this improvement disappears: the harmonic configuration performs 0.20\dB{} worse (\cref{tab:rq2-coordinates}). These results support continuous projected positions as an important factor in the frequency gain. Selected rendered examples are shown in \cref{fig:qual2d3d}.

\paragraph{Randomizing positions within a patch.}
We further test whether being off the grid is sufficient to retain the frequency gain. We keep the patch containing each projected key unchanged, but replace its within-patch coordinates with uniformly sampled random offsets. Positions remain continuous, while their within-patch locations no longer preserve the projected geometry. The harmonic gain disappears with randomized offsets ($-0.03$\dB). This suggests that the benefit of fine frequencies depends on geometrically meaningful, reasonably accurate projected positions. \Cref{sup:sec:geometric-error} quantifies this sensitivity: in trained models, camera-pose errors that shift projections by about one pixel at test time remove most of the gain ($+0.25$ to $+0.03$\dB), whereas applying 1\px{} Gaussian position noise during both training and testing still leaves a gain of $+0.41$\dB{} ($+0.57$\dB{} without noise, 10k steps).

{
\paragraph{Varying the frequency range.}
We next examine how performance changes as finer frequencies are introduced (\cref{fig:sweep}; details in \cref{sup:sec:sweep}). For this analysis, we use eight log-spaced periods, fixing the longest at 1182\px{} and varying the shortest. With continuous projection, reducing the shortest period from 50 to 8\px{} improves PSNR, while further reductions yield smaller changes. After snapping, none of the tested configurations outperforms the original. This trend supports the benefit of finer frequencies at continuous projected positions.
\par}

\begin{figure}[t]
\centering
\includegraphics[width=\linewidth]{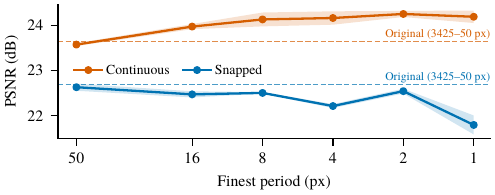}
\caption{\textbf{Finer frequencies improve performance under continuous projection (RQ2).} Eight log-spaced periods with the longest fixed at 1182\px{} and the shortest varied. Mean PSNR over three seeds; shading indicates $\pm$1 standard deviation.}
\label{fig:sweep}
\end{figure}
\par
\endgroup

\begin{figure}[t]
\centering
\input{fig/korender/figure}
\caption{\textbf{Effects of removing fine-frequency rotations\ (RQ3).} In a selected example, removing the cross-view 8 and 4\px{} rotations through V/O blurs fine detail, while Q/K removal changes little. Crops appear above error maps (shared scale), with crop PSNR.}
\label{fig:korender}
\end{figure}
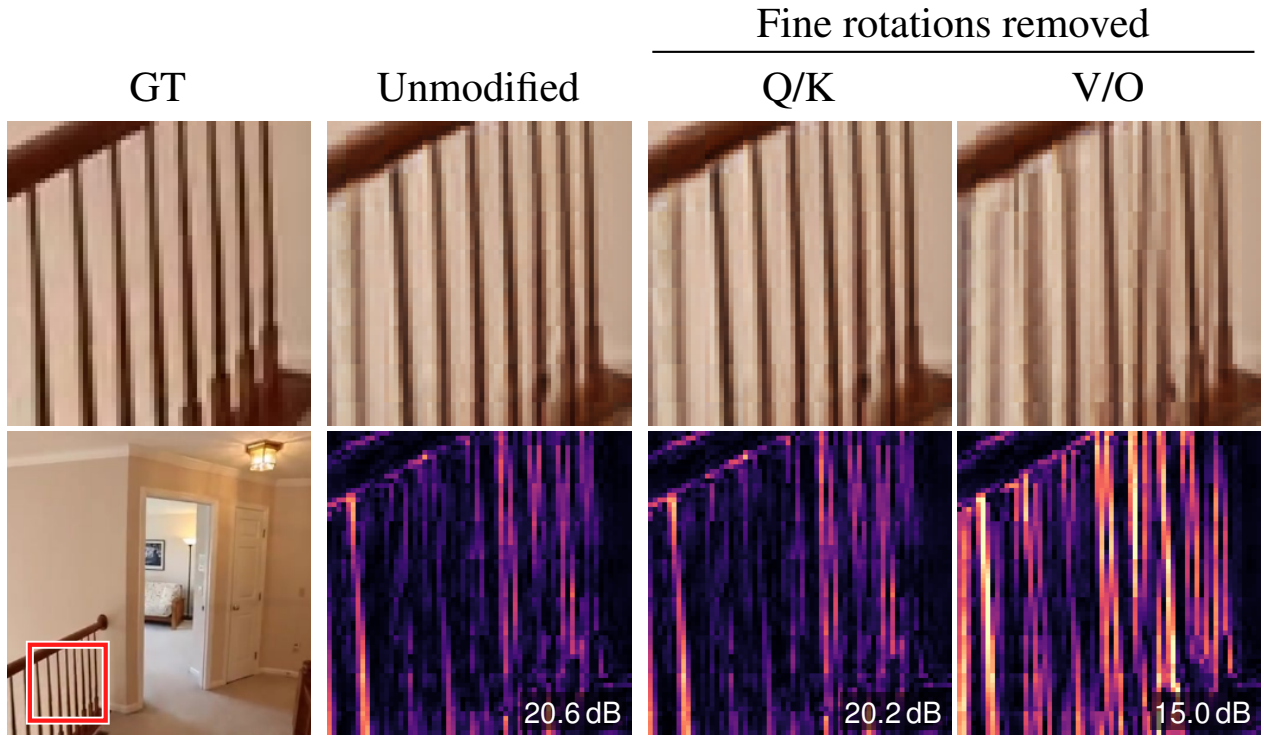

\begingroup
\subsection{Effects on attention (RQ3)}
\label{sec:results-where}
\label{sec:rq3}

RQ2 links the frequency gain to continuous projected positions. We next examine how the trained model uses the fine-frequency rotations.

\paragraph{Attention weights or feature transfer?}
Q/K rotations affect attention weights, while V/O rotations affect feature transfer. In the trained WorldRoPE model with our frequency configuration, we separately remove selected cross-view rotations in Q/K or V/O at test time by setting their angles to zero, preserving encoding magnitudes and feature channels. For the 8 and 4\px{} bands, removal lowers PSNR by 2.87\dB{} through V/O, compared with 0.09\dB{} through Q/K (\cref{tab:rq3-paths}). This indicates stronger reliance on these rotations during feature transfer, with greater detail loss after V/O removal (\cref{fig:korender}).

\paragraph{Comparison with coarser bands.}
We repeat the intervention for the three coarser band pairs (\cref{tab:rq3-paths}). All show larger PSNR drops through Q/K than V/O; for the 102 and 231\px{} pair, the drops are 10.33 and 1.13\dB, respectively. Coarser rotations therefore mainly affect attention weights, whereas the fine rotations mainly support feature transfer.

\paragraph{Dependence on the longest periods.}
Among the coarser band pairs, removing the longest periods, 523 and 1182\px, causes the smallest PSNR drops through both Q/K and V/O: 2.29 and 0.27\dB, respectively. The model therefore relies less on these rotations than on the intermediate-period bands. This reduced sensitivity suggests that extending the frequency range to still longer periods may offer limited additional benefit in this setting. Together with the gains in RQ1, these observations motivate allocating part of the available frequency budget to finer periods.

{
\paragraph{Training from scratch.}
To complement these test-time interventions, we train models from scratch with the 8 and 4\px{} rotations applied only in Q/K or only in V/O, allowing the model to adapt. Keeping them only in V/O matches the full configuration (24.21\dB{} for both), while keeping them only in Q/K yields 23.92\dB{} (details in \cref{sup:sec:path-retraining}).
\par}

\begin{table}[t]
\input{tables/rq3_paths}
\end{table}
\par
\endgroup

\begingroup
\subsection{Applicability across settings (RQ4)}
\label{sec:results-transfer}
\label{sec:rq4}

We finally examine how the benefits vary across datasets, tasks, and architectures.

\begin{table*}[t]
\input{tables/rq4_applicability_wide}
\end{table*}

\paragraph{Cross-dataset transfer.}
We evaluate the RealEstate10K-trained models on DL3DV without additional training. With footprint attenuation disabled in both configurations, the proposed frequency configuration improves mean PSNR by 0.54\dB{} at a 10-frame gap and 0.24\dB{} at a 50-frame gap across three training seeds (\cref{tab:rq4-applicability-wide}). These results show that the improvement transfers to another dataset, although its magnitude varies with the evaluation setting.

\paragraph{More input views.}
Evaluating the 80k checkpoints with more input views increases the gain: for WorldRoPE, from $+0.25$\dB{} with two views to $+0.38$ and $+0.34$\dB{} with four and eight views; for RayRoPE, from $+0.13$ to $+0.29$ and $+0.58$\dB{} (\cref{sup:sec:rayrope-views}).

\paragraph{Object-centric novel view synthesis.}
Original and Ours achieve similar PSNR on Objaverse: 22.37 and 22.38\dB{} after 80k steps, with one seed each (\cref{tab:rq4-applicability-wide}). We hypothesize that this relates to the camera setting: the Objaverse views are much more widely separated than RealEstate10K views (on average 57$^\circ$ from the nearest input view) and may share less visible content. Feature transfer may therefore rely less on fine-frequency V/O rotations. We repeat the RQ3 intervention on the Objaverse-trained model to measure its dependence on fine rotations. Removing cross-view 8 and 4\px{} V/O rotations lowers PSNR by only 0.25\dB, versus 2.87\dB{} on RealEstate10K. The model also predicts broader projected-position distributions. Averaging rotations over these distributions can cancel fine-frequency signals. These observations support weaker use of fine positional information in this setting; detailed results are provided in \cref{sup:sec:removal,sup:sec:position-strength}.

\paragraph{Depth estimation with UniMatch.}
The original and proposed configurations perform comparably across the DeMoN test subsets (\cref{tab:rq4-applicability-wide}). A possible explanation is that UniMatch already evaluates continuous cross-view correspondences through plane sweep: it projects candidate depths into the other view and samples features at sub-pixel positions after attention~\cite{unimatch}. This may reduce its reliance on fine-frequency rotations within attention. Removing the cross-view V/O rotations of the 8 and 4\px{} bands raises AbsRel by only 1--7\% in the evaluated checkpoint, while removing the 20 and 45\px{} bands causes substantially larger errors (\cref{sup:sec:depth-analyses}).

\begin{figure}[t]
\centering
\includegraphics[width=\linewidth]{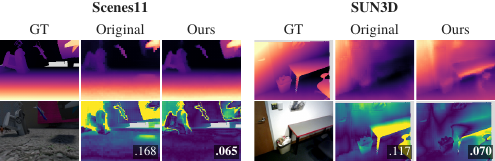}
\caption{\textbf{Fine frequencies improve two-view depth estimation with an LVSM-style transformer (RQ4).} Examples from Scenes11 and SUN3D. Top: ground-truth and predicted inverse depth; bottom: the first input image and error maps, with AbsRel.}
\label{fig:lvsmdepth-qual}
\end{figure}

\paragraph{Depth estimation with an LVSM-style transformer.}
To test whether fine frequencies are more beneficial when depth is predicted directly from transformer features, we adapt a lightweight LVSM-style transformer to two-view depth prediction. The model jointly processes patch tokens from both images and uses a linear head to predict an $8\times8$ inverse-depth patch from each token of the first input image, without a plane sweep or cost volume. Using the same DeMoN data and training schedule, the proposed frequency configuration reduces AbsRel by approximately 31\%, 15\%, and 10\% on Scenes11~\cite{demon}, SUN3D~\cite{sun3d}, and RGB-D~\cite{rgbdslam}, respectively, compared with the original frequencies (\cref{tab:rq4-applicability-wide}). Improvements occur in all nine seed--subset comparisons. \Cref{fig:lvsmdepth-qual} illustrates improvements over broad surface regions, while inaccuracies remain around object boundaries. These results demonstrate benefits beyond novel view synthesis and suggest that their magnitude depends on how the model processes cross-view information. Full protocols and additional analyses are provided in \cref{sup:sec:depth-analyses,sup:sec:protocols}.
\par
\endgroup

%% file: tables/rq2_coordinates.tex
\begingroup
\captionsetup{type=table,skip=4pt}
\caption{\textbf{Fine-frequency gains depend on projected positions (RQ2).}
WorldRoPE, 10k steps. Mean PSNR (dB) over three seeds; subscripts indicate standard deviations.
Each row uses its projected key positions in both training and evaluation.}
\label{tab:rq2-coordinates}
\label{tab:snap}
\label{tab:harm}
\centering
\small
\setlength{\tabcolsep}{2pt}
\renewcommand{\arraystretch}{1.04}
\newcommand{\rqcoordstat}[2]{\ensuremath{#1_{\pm #2}}}
\begin{tabular*}{\linewidth}{@{\extracolsep{\fill}}lcc@{}}
\toprule
Projected key positions & Original & Ours \\
\midrule
Continuous projection & \rqcoordstat{23.64}{.02} & \rqcoordstat{\mathbf{24.21}}{.06} \\
Snapped to grid & \rqcoordstat{22.69}{.04} & \rqcoordstat{22.49}{.05} \\
Random within-patch offsets & \rqcoordstat{22.65}{.04} & \rqcoordstat{22.62}{.03} \\
\bottomrule
\end{tabular*}
\endgroup

%% file: fig/qual2d3d/figure.tex
\providecommand{\qualdir}{fig/qual2d3d}
\expandafter\def\csname qual-176-coarse_snap\endcsname{19.0}
\expandafter\def\csname qual-176-coarse_snap-view\endcsname{22.10}
\expandafter\def\csname qual-176-harm_snap\endcsname{18.8}
\expandafter\def\csname qual-176-harm_snap-view\endcsname{21.62}
\expandafter\def\csname qual-176-coarse_cont\endcsname{21.6}
\expandafter\def\csname qual-176-coarse_cont-view\endcsname{25.02}
\expandafter\def\csname qual-176-harm_cont\endcsname{28.1}
\expandafter\def\csname qual-176-harm_cont-view\endcsname{29.43}
\expandafter\def\csname qual-176-seed\endcsname{2}
\expandafter\def\csname qual-176-x\endcsname{168}
\expandafter\def\csname qual-176-y\endcsname{6}
\expandafter\def\csname qual-182-coarse_snap\endcsname{20.5}
\expandafter\def\csname qual-182-coarse_snap-view\endcsname{23.21}
\expandafter\def\csname qual-182-harm_snap\endcsname{20.4}
\expandafter\def\csname qual-182-harm_snap-view\endcsname{22.42}
\expandafter\def\csname qual-182-coarse_cont\endcsname{24.2}
\expandafter\def\csname qual-182-coarse_cont-view\endcsname{26.72}
\expandafter\def\csname qual-182-harm_cont\endcsname{28.0}
\expandafter\def\csname qual-182-harm_cont-view\endcsname{28.24}
\expandafter\def\csname qual-182-seed\endcsname{2}
\expandafter\def\csname qual-182-x\endcsname{119}
\expandafter\def\csname qual-182-y\endcsname{0}
\providecommand{\qualnum}[2]{\csname qual-#1-#2\endcsname}
\definecolor{qualbox}{HTML}{FF1A1A}%
\begingroup
\pgfmathsetlengthmacro{\qg}{1.1pt}%
\pgfmathsetlengthmacro{\qG}{3.2pt}%
\pgfmathsetlengthmacro{\qt}{(\linewidth - 2*\qg - 2*\qG - 1.2pt) / 5}%
\pgfmathsetlengthmacro{\qS}{3.2pt}%
\def\qcfgs{coarse_snap,harm_snap,coarse_cont,harm_cont}%
\pgfmathsetlengthmacro{\qxA}{\qt + \qG}%
\pgfmathsetlengthmacro{\qxB}{2*\qt + \qG + \qg}%
\pgfmathsetlengthmacro{\qxC}{3*\qt + 2*\qG + \qg}%
\pgfmathsetlengthmacro{\qxD}{4*\qt + 2*\qG + 2*\qg}%
\def\qualscene#1#2{%
  \pgfmathsetlengthmacro{\qy}{#2}%
  \pgfmathsetlengthmacro{\qyy}{#2 - \qt - \qg}%
  \node[anchor=north west, inner sep=0] at (0, \qy) {\includegraphics[width=\qt, height=\qt]{\qualdir/tiles/s#1_gt}};
  \node[anchor=north west, inner sep=0] at (0, \qyy) {\includegraphics[width=\qt, height=\qt]{\qualdir/tiles/s#1_full}};
  \foreach \bc/\bw in {white/1.5pt, qualbox/.8pt}%
    \draw[\bc, line width=\bw] ($(0, \qyy) + (\csname qual-#1-x\endcsname/256*\qt, -\csname qual-#1-y\endcsname/256*\qt)$)
      rectangle ++(.25*\qt, -.25*\qt);
  \foreach \c/\x/\f in {coarse_snap/\qxA/\relax, harm_snap/\qxB/\relax, coarse_cont/\qxC/\relax, harm_cont/\qxD/\bfseries} {
    \node[anchor=north west, inner sep=0] at (\x, \qy) {\includegraphics[width=\qt, height=\qt]{\qualdir/tiles/s#1_\c}};
    \node[anchor=north west, inner sep=0] at (\x, \qyy) {\includegraphics[width=\qt, height=\qt]{\qualdir/tiles/s#1_\c_err}};
    \node[anchor=south east, inner sep=.8pt, text height=1.1ex, text depth=.1ex, font=\fontsize{5.5}{6}\selectfont\sffamily\f, text=white, fill=black,
          fill opacity=.55, text opacity=1] at ($(\x, \qyy) + (\qt, -\qt) + (-.6pt, .6pt)$) {\csname qual-#1-\c\endcsname\,dB};
  }
}
\begin{tikzpicture}[font=\footnotesize, lab/.style={text height=1.5ex, text depth=.25ex}]
  \foreach \x/\t in {0/GT, \qxA/Original, \qxB/Ours, \qxC/Original, \qxD/Ours}
    \node[lab, anchor=south, inner sep=1pt] at ($(\x, 1.5pt) + (.5*\qt, 0)$) {\t};
  \draw[line width=.4pt] ($(\qxA, 13pt) + (1pt, 0)$) -- ($(\qxB, 13pt) + (\qt - 1pt, 0)$)
    node[lab, midway, above, inner sep=1.5pt] {Snapped to patch grid};
  \draw[line width=.4pt] ($(\qxC, 13pt) + (1pt, 0)$) -- ($(\qxD, 13pt) + (\qt - 1pt, 0)$)
    node[lab, midway, above, inner sep=1.5pt] {Continuous};
  \qualscene{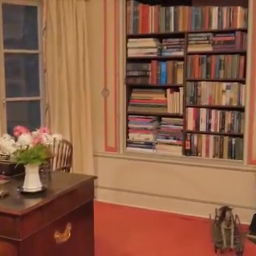}{0pt}
  \qualscene{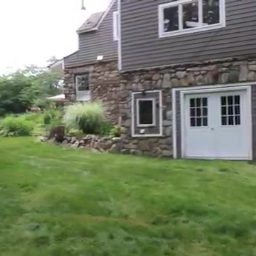}{-2*\qt - \qg - \qS}
\end{tikzpicture}%
\endgroup

%% file: tables/rq3_paths.tex
\begingroup
\captionsetup{type=table,skip=4pt}
\caption{\textbf{Effects of removing rotations across frequency bands (RQ3).}
Selected cross-view rotations are removed from Q/K or V/O while preserving magnitudes.
Values are mean $\Delta$PSNR (dB) relative to the unmodified model, with standard errors over 100 RealEstate10K scenes.
Bold marks the larger drop.}
\label{tab:rq3-paths}
\label{tab:mechanism}
\centering
\small
\setlength{\tabcolsep}{4pt}
\renewcommand{\arraystretch}{1.04}
\newcommand{\rqpathstat}[2]{\ensuremath{#1_{\pm #2}}}
\begin{tabular*}{\linewidth}{@{\extracolsep{\fill}}lcc@{}}
\toprule
Bands (periods in px) & Q/K $\Delta$PSNR & V/O $\Delta$PSNR \\
\midrule
Fine: 8, 4 & \rqpathstat{-0.09}{.02} & \rqpathstat{\mathbf{-2.87}}{.20} \\
Mid: 20, 45 & \rqpathstat{\mathbf{-5.31}}{.30} & \rqpathstat{-3.15}{.18} \\
Coarse: 102, 231 & \rqpathstat{\mathbf{-10.33}}{.38} & \rqpathstat{-1.13}{.13} \\
Coarsest: 523, 1182 & \rqpathstat{\mathbf{-2.29}}{.13} & \rqpathstat{-0.27}{.05} \\
\bottomrule
\end{tabular*}
\endgroup

%% file: fig/korender/figure.tex
\providecommand{\kodir}{fig/korender}
\def\komedian{-2.30}
\def\komeanvo{-2.87}\def\komeanl{-0.09}
\def\kosamemax{0.003}
\expandafter\def\csname ko-0-base\endcsname{20.6}
\expandafter\def\csname ko-0-L_cross\endcsname{20.2}
\expandafter\def\csname ko-0-VO_cross\endcsname{15.0}
\expandafter\def\csname ko-0-x\endcsname{20}
\expandafter\def\csname ko-0-y\endcsname{181}
\expandafter\def\csname ko-1-base\endcsname{27.8}
\expandafter\def\csname ko-1-L_cross\endcsname{27.7}
\expandafter\def\csname ko-1-VO_cross\endcsname{18.1}
\expandafter\def\csname ko-1-x\endcsname{96}
\expandafter\def\csname ko-1-y\endcsname{8}
\definecolor{kobox}{HTML}{FF1A1A}
\begingroup
\pgfmathsetlengthmacro{\kg}{1.1pt}%
\pgfmathsetlengthmacro{\kG}{3.2pt}%
\pgfmathsetlengthmacro{\kt}{(\linewidth - \kg - 2*\kG - 1.2pt) / 4}%
\pgfmathsetlengthmacro{\kS}{3.2pt}%
\pgfmathsetlengthmacro{\kxA}{\kt + \kG}%
\pgfmathsetlengthmacro{\kxB}{2*\kt + 2*\kG}%
\pgfmathsetlengthmacro{\kxC}{3*\kt + 2*\kG + \kg}%
\def\korow#1#2{%
  \pgfmathsetlengthmacro{\ky}{#2}%
  \pgfmathsetlengthmacro{\kyy}{#2 - \kt - \kg}%
  \node[anchor=north west, inner sep=0] at (0, \ky) {\includegraphics[width=\kt, height=\kt]{\kodir/tiles/r#1_gt}};
  \node[anchor=north west, inner sep=0] at (0, \kyy) {\includegraphics[width=\kt, height=\kt]{\kodir/tiles/r#1_full}};
  \foreach \bc/\bw in {white/1.5pt, kobox/.8pt}%
    \draw[\bc, line width=\bw] ($(0, \kyy) + (\csname ko-#1-x\endcsname/256*\kt, -\csname ko-#1-y\endcsname/256*\kt)$)
      rectangle ++(.25*\kt, -.25*\kt);
  \foreach \c/\x in {base/\kxA, L_cross/\kxB, VO_cross/\kxC} {
    \node[anchor=north west, inner sep=0] at (\x, \ky) {\includegraphics[width=\kt, height=\kt]{\kodir/tiles/r#1_\c}};
    \node[anchor=north west, inner sep=0] at (\x, \kyy) {\includegraphics[width=\kt, height=\kt]{\kodir/tiles/r#1_\c_err}};
    \node[anchor=south east, inner sep=.8pt, text height=1.1ex, text depth=.1ex, font=\fontsize{5.5}{6}\selectfont\sffamily, text=white, fill=black,
          fill opacity=.55, text opacity=1] at ($(\x, \kyy) + (\kt, -\kt) + (-.6pt, .6pt)$) {\csname ko-#1-\c\endcsname\,dB};
  }
}
\begin{tikzpicture}[font=\footnotesize, lab/.style={text height=1.5ex, text depth=.25ex}]
  \foreach \x/\t in {0/GT, \kxA/Unmodified, \kxB/{Q/K}, \kxC/{V/O}}
    \node[lab, anchor=south, inner sep=1pt] at ($(\x, 1.5pt) + (.5*\kt, 0)$) {\t};
  \draw[line width=.4pt] ($(\kxB, 13pt) + (1pt, 0)$) -- ($(\kxC, 13pt) + (\kt - 1pt, 0)$)
    node[lab, midway, above, inner sep=1.5pt] {Fine rotations removed};
  \korow{0}{0pt}
\end{tikzpicture}%
\endgroup

%% file: tables/rq4_applicability_wide.tex
\begingroup
\captionsetup{type=table,skip=4pt}
\caption{\textbf{Applicability across datasets, tasks, and architectures (RQ4).}
Novel view synthesis on DL3DV and Objaverse (PSNR$\uparrow$); two-view depth estimation on DeMoN (AbsRel$\downarrow$).
Values are three-seed means; subscripts indicate standard deviations, except Objaverse (one seed).
$^\dagger$Original enables footprint attenuation; Ours disables it.
Both disable it elsewhere.}
\label{tab:rq4-applicability-wide}
\centering
\small
\setlength{\tabcolsep}{3pt}
\renewcommand{\arraystretch}{1.04}
\newcommand{\rqfourstat}[2]{\ensuremath{#1_{\pm #2}}}
\begin{tabular*}{\linewidth}{@{\extracolsep{\fill}}lccccccccc@{}}
\toprule
\multirow{2}{*}{Freq.}
& \multicolumn{2}{c}{DL3DV (PSNR$\uparrow$)}
& \multirow{2}{*}{\shortstack{Objaverse$^\dagger$\\(PSNR$\uparrow$)}}
& \multicolumn{3}{c}{UniMatch$^\dagger$ (AbsRel$\downarrow$)}
& \multicolumn{3}{c}{LVSM-depth (AbsRel$\downarrow$)} \\
\cmidrule(lr){2-3}\cmidrule(lr){5-7}\cmidrule(lr){8-10}
& 10-frame gap & 50-frame gap &
& Scenes11 & SUN3D & RGB-D & Scenes11 & SUN3D & RGB-D \\
\midrule
Original
& \rqfourstat{27.77}{.06} & \rqfourstat{17.71}{.11} & 22.37
& \rqfourstat{.088}{.008} & \rqfourstat{.124}{.004} & \rqfourstat{.122}{.004}
& \rqfourstat{.173}{.022} & \rqfourstat{.158}{.017} & \rqfourstat{.130}{.006} \\
Ours
& \rqfourstat{\mathbf{28.31}}{.13} & \rqfourstat{\mathbf{17.95}}{.07} & 22.38
& \rqfourstat{.089}{.007} & \rqfourstat{.122}{.004} & \rqfourstat{.118}{.011}
& \rqfourstat{\mathbf{.119}}{.002} & \rqfourstat{\mathbf{.135}}{.004} & \rqfourstat{\mathbf{.117}}{.004} \\
\bottomrule
\end{tabular*}
\endgroup

%% file: sec/7_discussion.tex
\begingroup
\needspace{5\baselineskip}\section{Discussion and limitations}
\label{sec:discussion}

\paragraph{Design implications.}
Our results suggest that rotary frequency selection depends on both the positions used by attention and how information is transferred between views.
Continuous projections expose positional variation that is hidden on the patch grid.
Both test-time removal and training from scratch indicate that the fine-frequency rotations primarily support feature transfer in the evaluated WorldRoPE setting, whereas coarser rotations have a stronger effect on attention weights.
This difference motivates investigating whether Q/K and V/O benefit from different frequency allocations.

\paragraph{Frequency selection.}
Our frequency-range sweep shows smaller gains from further refinement once the shortest period reaches approximately one patch.
However, the suitable range may change with patch spacing, geometric uncertainty, and architecture.
More systematic frequency selection, potentially informed by uncertainty in projected positions~(\cref{sup:sec:geometry-analyses}), is therefore a promising direction.

\paragraph{Evaluation scope.}
Our evaluation covers multiple encodings and both novel view synthesis and depth estimation, but remains limited in model scale and image resolution.
The differing gains across datasets and architectures also show that finer frequencies do not provide uniform benefits.
Broader evaluation would help establish how their usefulness depends on the available geometry, the model's mechanism for combining views, and the prediction task.
\par
\endgroup

%% file: sec/8_conclusion.tex
\begingroup
\section{Conclusion}
\label{sec:conclusion}
We identify a key distinction between patch-grid and continuous cross-view positions: rotary patterns that are indistinguishable on the grid can differ between patch centers.
Guided by this insight, we introduce a frequency configuration combining fine patch harmonics with coarser bands.
Our experiments indicate that its benefit relies on accurate continuous projections and, in our main setting, arises mainly through feature transfer between views.
These dependencies may explain why the gains, observed in both novel view synthesis and depth estimation, vary across datasets and architectures.
More broadly, our findings suggest that rotary frequencies in multi-view attention should be chosen with continuous cross-view positions in mind, rather than inherited directly from 2D image RoPE.
\par
\endgroup

%% file: sec/S_supplement.tex
\input{sec/supplement/s1_generalization}
\input{sec/supplement/s2_allocation}

\input{sec/supplement/s3_geometric_error}
\input{sec/supplement/s4_controls}
\input{sec/supplement/s5_uncertainty}
\input{sec/supplement/s6_protocols}
\input{sec/supplement/s8_grid}

%% file: sec/supplement/s1_generalization.tex
\section{Results across encodings, training length, and views}
\label{sup:sec:generalization}
\label{sup:sec:applicability}
This section lists the frequency configurations of all encodings, compares the gains after 10k and 80k training steps, and extends the evaluation to more input views and another dataset.

\subsection{Frequency configurations of the encodings}
\label{sup:sec:frequencies}
\Cref{sup:tab:frequencies} lists the image-plane periods of every configuration.
All encodings use the same 24 rotary channel pairs of a 48-dimensional attention head but divide them among different coordinates, resulting in different numbers of bands:
\begin{itemize}[leftmargin=*,itemsep=0pt,topsep=2pt]
\item WorldRoPE: projected position $(u,v)$ and depth, giving 8 bands per image axis;
\item URoPE: projected position $(u,v)$ only, giving 12 bands per axis;
\item PRoPE: half of the head for its camera-matrix transform and half for 2D RoPE on the image grid, giving 6 bands per axis;
\item RayRoPE (one ray per key): camera center and projected ray direction, three coordinates each, giving 4 bands per coordinate.
\end{itemize}
Our configurations keep each encoding's number of bands and change only the periods of its image-plane coordinates (for RayRoPE, the projected-direction coordinates).
The finest two periods become the patch harmonics, 8 and 4\px, and the remaining periods are spaced evenly on a log scale from 1182 to 20\px.
RayRoPE has only four bands; it uses a single harmonic, keeping three coarser bands, and spaces all four periods evenly on a log scale from 1182 to 8\px.

\begin{table*}[t]
\captionsetup{skip=4pt}
\caption{\textbf{Image-position frequency configurations.} Periods for 8\px{} patches and $256\times256$ NVS inputs, listed from largest to smallest and rounded to integer pixels (one decimal place for RayRoPE~(Ours)). Band counts refer to each image-plane axis of the modified component.}
\label{sup:tab:frequencies}
\centering\small
\setlength{\tabcolsep}{4pt}
\begin{tabular*}{\textwidth}{@{\extracolsep{\fill}}llcl@{}}
\toprule
Encoding & Configuration & Bands & Periods in pixels, largest to smallest \\
\midrule
WorldRoPE & Original & 8 & 3425, 1874, 1025, 561, 307, 168, 92, 50 \\
& Ours & 8 & 1182, 523, 231, 102, 45, 20, 8, 4 \\
PRoPE & Original & 6 & 2333, 1083, 503, 233, 108, 50 \\
& Ours & 6 & 1182, 303, 78, 20, 8, 4 \\
URoPE & Original & 12 & 3425, 2333, 1590, 1083, 738, 503, 342, 233, 159, 108, 74, 50 \\
& Ours & 12 & 1182, 751, 477, 303, 193, 123, 78, 50, 31, 20, 8, 4 \\
RayRoPE (1 ray) & Original & 4 & 2048, 683, 228, 76 \\
& Ours & 4 & 1182, 223.5, 42.3, 8 \\
\bottomrule
\end{tabular*}

\end{table*}

\subsection{Encoding families at 10k and 80k steps}
\label{sup:sec:family80k}
\cref{tab:rq1-performance}(b) compares the encoding families after 80k steps.
\Cref{sup:tab:family80k} sets the PRoPE, RayRoPE, and URoPE results beside their 10k-step counterparts, with WorldRoPE for reference.
For RayRoPE, every seed improves at both training lengths, and SSIM and LPIPS also improve at 80k.

\paragraph{Why the gains differ.}
For the three projection-based encodings, the gain is smaller after 80k steps than after 10k steps (\cref{sup:tab:family80k}): from $+0.57$ to $+0.25$\dB{} for WorldRoPE, from $+0.43$ to $+0.13$\dB{} for RayRoPE, and from $+0.17$ to $+0.01$\dB{} for URoPE.
PRoPE, whose image positions stay on the patch grid, changes little at both training lengths ($+0.03$ and $+0.04$\dB).
Within the same 80k schedule, our configuration nevertheless learns faster: on the 1000-scene subset evaluated during training, it is ahead at every evaluation point for WorldRoPE and RayRoPE, by up to 0.54\dB, and reaches the final PSNR of the original configuration at about 67k and 69k steps, respectively, about 15\% earlier.
For URoPE, the lead early in training vanishes after about 60k steps.
Part of the benefit therefore appears as faster learning, which the original configurations partly make up by the end of the schedule.

Beyond this common trend, the encodings differ in how they use the fine bands.
WorldRoPE and RayRoPE rely on their fine rotations mainly for feature transfer: removing them costs far more through V/O than through Q/K (\cref{sup:sec:removal}).
URoPE shows no such asymmetry; its fine bands are thus not used in the same way.
A possible explanation is the limited positional precision of fixed depth anchors: URoPE places each key at a few fixed depths rather than at a predicted depth.
On 200 RealEstate10K test scenes, these fixed-depth projections differ from the positions predicted by our WorldRoPE model by a median of 6.8\px.
Because WorldRoPE provides a learned reference rather than ground truth, this difference does not measure URoPE's geometric error directly.
Nevertheless, \cref{sup:sec:geometric-error} shows that the gain of fine frequencies already disappears when projected positions are shifted by about one pixel at test time. Position deviations of several pixels may therefore leave little room for the fine bands to help.
RayRoPE uses a single fine harmonic among its four bands, compared with two for WorldRoPE, which may contribute to its smaller gain.

\begin{table*}[t]
\captionsetup{skip=4pt}
\caption{\textbf{Encoding families at 10k and 80k steps.} Full-test RealEstate10K results over three seeds. PSNR values are means $\pm$ sample standard deviations; SSIM and LPIPS are means. $\Delta$ is the difference in mean PSNR from the original configuration of the same family and training duration. Periods are listed in \cref{sup:tab:frequencies}. WorldRoPE uses footprint attenuation off in both configurations; its rows repeat Tabs.~\ref{tab:rq2-coordinates} (10k) and~\ref{tab:rq1-performance}(a) (80k). The 80k PRoPE, RayRoPE, and URoPE rows repeat \cref{tab:rq1-performance}(b).}
\label{sup:tab:family80k}
\centering\small
\setlength{\tabcolsep}{3pt}
\begin{tabular*}{\textwidth}{@{\extracolsep{\fill}}llcccccc@{}}
\toprule
& & \multicolumn{2}{c}{10k steps} & \multicolumn{4}{c}{80k steps} \\
\cmidrule(lr){3-4}\cmidrule(lr){5-8}
Encoding & Configuration & PSNR$\uparrow$ & $\Delta$ & PSNR$\uparrow$ & SSIM$\uparrow$ & LPIPS$\downarrow$ & $\Delta$ \\
\midrule
WorldRoPE & Original & $23.64\pm.02$ & --- & $26.69\pm.08$ & .8443 & .0732 & --- \\
& Ours & $24.21\pm.06$ & $+0.57$ & $26.94\pm.02$ & .8513 & .0704 & $+0.25$ \\
\midrule
RayRoPE & Original & $23.28\pm.04$ & --- & $26.49\pm.03$ & .8394 & .0770 & --- \\
& Ours & $23.71\pm.08$ & $+0.43$ & $26.62\pm.02$ & .8435 & .0754 & $+0.13$ \\
\midrule
URoPE & Original & $23.41\pm.04$ & --- & $26.35\pm.02$ & .8361 & .0771 & --- \\
& Ours & $23.58\pm.04$ & $+0.17$ & $26.36\pm.02$ & .8355 & .0779 & $+0.01$ \\
\midrule
PRoPE & Original & $22.05\pm.05$ & --- & $25.59\pm.04$ & .8162 & .0882 & --- \\
& Ours & $22.08\pm.07$ & $+0.03$ & $25.63\pm.04$ & .8175 & .0875 & $+0.04$ \\
\bottomrule
\end{tabular*}
\end{table*}

\subsection{More input views and cross-dataset evaluation}
\label{sup:sec:rayrope-views}
\Cref{sup:tab:rayrope-views} evaluates the 80k checkpoints of WorldRoPE and RayRoPE with more input views and on DL3DV without further training.
Four- and eight-view evaluation uses 1000 RealEstate10K scenes with three targets each; DL3DV uses 140 scenes, with four targets per scene at a 10-frame gap and 48 at a 50-frame gap.
For both encodings, the gain is larger with more input views: for WorldRoPE, it rises from $+0.25$\dB{} with two views to $+0.38$ and $+0.34$\dB{} with four and eight views; for RayRoPE, from $+0.13$ to $+0.29$ and $+0.58$\dB.
On DL3DV, both encodings improve at a 10-frame gap ($+0.54$ and $+0.28$\dB).
At a 50-frame gap, WorldRoPE still improves ($+0.24$\dB), whereas RayRoPE does not ($-0.09$\dB), despite a lower LPIPS. As on Objaverse, such widely separated views may weaken the fine-frequency signal (\cref{sup:sec:position-strength}).

\begin{table*}[t]
\captionsetup{skip=4pt}
\caption{\textbf{More input views and cross-dataset evaluation.} 80k-step checkpoints; DL3DV is evaluated without additional training. PSNR values are means $\pm$ sample standard deviations over three seeds; $\Delta$ is the difference in mean PSNR; SSIM and LPIPS are seed means. PSNR is computed per scene from the MSE pooled over its targets and then averaged over scenes, following the released evaluation code of WorldRoPE and RayRoPE~\cite{worldrope,rayrope}. WorldRoPE uses footprint attenuation off in both configurations; its two-view and DL3DV rows repeat Tabs.~\ref{tab:rq1-performance}(a) and~\ref{tab:rq4-applicability-wide}.}
\label{sup:tab:rayrope-views}
\centering\small
\setlength{\tabcolsep}{3pt}
\begin{tabular*}{\textwidth}{@{\extracolsep{\fill}}llccccccc@{}}
\toprule
& & \multicolumn{3}{c}{PSNR$\uparrow$} & \multicolumn{2}{c}{SSIM$\uparrow$} & \multicolumn{2}{c}{LPIPS$\downarrow$} \\
\cmidrule(lr){3-5}\cmidrule(lr){6-7}\cmidrule(lr){8-9}
Encoding & Setting & Original & Ours & $\Delta$ & Original & Ours & Original & Ours \\
\midrule
WorldRoPE & RealEstate10K, 2 views & $26.69\pm.08$ & $26.94\pm.02$ & $+0.25$ & .8443 & .8513 & .0732 & .0704 \\
& RealEstate10K, 4 views & $28.30\pm.20$ & $28.68\pm.05$ & $+0.38$ & .8891 & .9010 & .0573 & .0527 \\
& RealEstate10K, 8 views & $28.71\pm.57$ & $29.05\pm.16$ & $+0.34$ & .9000 & .9158 & .0534 & .0501 \\
& DL3DV, gap 10 & $27.77\pm.06$ & $28.31\pm.13$ & $+0.54$ & .8648 & .8783 & .0612 & .0574 \\
& DL3DV, gap 50 & $17.71\pm.11$ & $17.95\pm.07$ & $+0.24$ & .5322 & .5495 & .3811 & .3642 \\
\midrule
RayRoPE & RealEstate10K, 2 views & $26.49\pm.03$ & $26.62\pm.02$ & $+0.13$ & .8394 & .8435 & .0770 & .0754 \\
& RealEstate10K, 4 views & $28.22\pm.04$ & $28.51\pm.06$ & $+0.29$ & .8888 & .8950 & .0577 & .0549 \\
& RealEstate10K, 8 views & $28.67\pm.23$ & $29.25\pm.24$ & $+0.58$ & .9011 & .9125 & .0522 & .0474 \\
& DL3DV, gap 10 & $27.59\pm.05$ & $27.87\pm.09$ & $+0.28$ & .8600 & .8670 & .0653 & .0627 \\
& DL3DV, gap 50 & $17.58\pm.05$ & $17.49\pm.11$ & $-0.09$ & .5254 & .5251 & .3961 & .3858 \\
\bottomrule
\end{tabular*}
\end{table*}

%% file: sec/supplement/s2_allocation.tex
\section{Frequency allocation}
\label{sup:sec:allocation}
\label{sup:sec:followups}
This section examines which parts of our frequency configuration produce the gain. All runs use WorldRoPE with footprint attenuation disabled, the shortened 10k-step schedule (\cref{sup:sec:protocols}), and the full RealEstate10K test set.

\subsection{Coarse-period redistribution and fine periods}
\label{sup:sec:factorial}
Our configuration changes two things at once: it redistributes the six coarse periods (3425--168\px{} becomes 1182--20\px) and replaces the two finest periods (92 and 50\px{} become 8 and 4\px).
To separate their contributions, we train all four combinations of original or redistributed coarse periods with the 92/50 or 8/4\px{} finest pair (\cref{sup:tab:factorial}).

\begin{table*}[t]
\captionsetup{skip=4pt}
\caption{\textbf{Fine-band replacement and coarse-band redistribution.} Matched 10k-step WorldRoPE training, three seeds, full test set. PSNR uses mean $\pm$ sample standard deviation; SSIM and LPIPS are means. $\Delta$PSNR is the difference in mean PSNR from the original configuration.}
\label{sup:tab:factorial}
\centering\small
\setlength{\tabcolsep}{4pt}
\begin{tabular*}{\textwidth}{@{\extracolsep{\fill}}llcccc@{}}
\toprule
Six-band part & Finest pair (px) & PSNR$\uparrow$ & SSIM$\uparrow$ & LPIPS$\downarrow$ & $\Delta$PSNR \\
\midrule
Original & 92, 50 & $23.64\pm.02$ & .7535 & .1474 & --- \\
Original & 8, 4 & $23.45\pm.07$ & .7492 & .1614 & $-0.19$ \\
Redistributed & 92, 50 & $23.86\pm.17$ & .7638 & .1441 & $+0.22$ \\
Redistributed & 8, 4 & $24.21\pm.06$ & .7783 & .1395 & $+0.57$ \\
\bottomrule
\end{tabular*}
\end{table*}

Neither change alone gives the full gain.
Redistributing the coarse periods while keeping 92/50\px{} improves PSNR by $+0.22$\dB; this redistribution itself already extends the coarse part down to 20\px.
On top of this, replacing 92/50\px{} with 8/4\px{} adds a further 0.35\dB, giving the full $+0.57$\dB.
In contrast, adding 8/4\px{} to the original coarse periods lowers PSNR by $0.19$\dB{} in every seed and raises LPIPS from .147 to .161.
That configuration has no periods between 168 and 8\px: the fine bands repeat every patch and thus encode only within-patch offsets, while the coarse bands change little between neighboring patches, leaving offsets of a few patches poorly resolved.
Fine periods thus appear helpful only when the coarse periods also cover this intermediate range.

\subsection{Non-harmonic fine periods}
\label{sup:sec:alternative-periods}
As noted in \cref{sec:continuous}, the gain does not require exact patch harmonics.
Keeping the six redistributed coarse periods and replacing 8 and 4\px{} with 9 and 4.5\px{} also improves over the original configuration (\cref{sup:tab:alternative-periods}): by $+0.44$\dB{}, compared with $+0.57$\dB{} for 8/4\px, with better SSIM and LPIPS in both cases.
We use patch harmonics because they are the identity at every grid offset and add no positional variation on the patch grid (\cref{sup:sec:rotations}).

\input{tables/sup_alternative_periods}

%% file: tables/sup_alternative_periods.tex
\begin{table*}[t]
\captionsetup{skip=4pt}
\caption{\textbf{Harmonic and non-harmonic fine periods.} WorldRoPE, 10k steps, footprint attenuation off, full RealEstate10K test set. Values are means over three seeds; $\pm$ values give sample standard deviations. The 9/4.5\px{} variant retains the six coarse periods of the 8/4\px{} variant. $\Delta$PSNR is the difference in mean PSNR from Original.}
\label{sup:tab:alternative-periods}
\centering\small
\newcommand{\supaltstat}[2]{\ensuremath{#1\pm#2}}
\begin{tabular*}{\textwidth}{@{\extracolsep{\fill}}lcccc@{}}
\toprule
Fine periods & PSNR$\uparrow$ & SSIM$\uparrow$ & LPIPS$\downarrow$ & $\Delta$PSNR \\
\midrule
Original & \supaltstat{23.64}{.02} & \supaltstat{.7535}{.0013} & \supaltstat{.1474}{.0020} & --- \\
8, 4 px & \supaltstat{24.21}{.06} & \supaltstat{.7783}{.0021} & \supaltstat{.1395}{.0010} & $+0.57$ \\
9, 4.5 px & \supaltstat{24.08}{.19} & \supaltstat{.7749}{.0067} & \supaltstat{.1384}{.0035} & $+0.44$ \\
\bottomrule
\end{tabular*}

\end{table*}

%% file: sec/supplement/s3_geometric_error.tex
\section{Sensitivity to geometric error}
\label{sup:sec:geometric-error}
RQ2 (\cref{sec:rq2}) shows that the gain depends on geometrically meaningful positions between patch centers.
We measure how errors in these positions change the gain in three settings: camera-pose error at test time, independent noise on each key position at test time, and noise during both training and testing.
All comparisons use WorldRoPE with footprint attenuation off.

\paragraph{Camera-pose error at test time.}
To simulate an error in the input camera poses, we slightly rotate each input camera about its own center, while the target camera stays exact, and evaluate the trained 80k models.
Because the camera center does not move, this rotation shifts every image point by an amount that does not depend on its depth; we can therefore choose the rotation angle such that image points move by $e$ pixels on average.
The rotation direction is random, but the same perturbation is used for all models, and they are thus compared under identical errors.
The gain shrinks from $+0.25$\dB{} without error to $+0.14$\dB{} at $e=0.5\px$ and is about zero for $e\geq1\px$ (\cref{sup:tab:pose-noise}).
This scale is expected: a 1\px{} displacement already rotates the 8 and 4\px{} bands by an eighth and a quarter of a turn; their relative phases thus no longer indicate the correct sub-patch offset, whereas the coarse bands are barely affected.
Beyond this point both configurations degrade similarly, and the fine bands neither help nor noticeably hurt.

\begin{table}[t]
\captionsetup{skip=4pt}
\caption{\textbf{Input-camera pose error.} Full-test PSNR for fixed 80k checkpoints. $e$ is the prescribed mean reprojection displacement; $\Delta$ is the difference in mean PSNR over three training seeds.}
\label{sup:tab:pose-noise}
\centering\small
\setlength{\tabcolsep}{3pt}
\begin{tabular*}{\linewidth}{@{\extracolsep{\fill}}lccc@{}}
\toprule
$e$ (px) & Original & Ours & $\Delta$ \\
\midrule
0 & $26.69\pm.08$ & $26.94\pm.02$ & $+0.25$ \\
0.5 & $25.87\pm.07$ & $26.01\pm.01$ & $+0.14$ \\
1 & $24.45\pm.05$ & $24.48\pm.01$ & $+0.03$ \\
2 & $22.20\pm.03$ & $22.14\pm.01$ & $-0.06$ \\
4 & $19.85\pm.01$ & $19.80\pm.01$ & $-0.05$ \\
\bottomrule
\end{tabular*}
\end{table}

\paragraph{Independent position noise at test time.}
Pose error moves all keys from an input view by nearly the same offset.
As a deliberately harsher test, we instead give each cross-view key its own random offset, drawn independently from a Gaussian with a per-coordinate standard deviation of $\sigma$ pixels.
The offsets are applied to the models trained without noise, fixed across layers, and identical for both configurations.
Our configuration loses its gain already at $\sigma=0.5\px$ (a mean displacement of about 0.6\px) and falls below the original configuration at $\sigma=1$ and $2\px$ (\cref{sup:tab:coordinate-noise}), whereas pose error of similar size still leaves part of the gain (\cref{sup:tab:pose-noise}).
A likely reason is that independent noise breaks the consistency between neighboring keys, and the model, trained with exact positions, has not learned to discount noisy ones.

\begin{table}[t]
\captionsetup{skip=4pt}
\caption{\textbf{Independent projected-position noise at inference.} Full-test PSNR for 80k checkpoints trained without noise. $\sigma$ is the per-coordinate jitter standard deviation. The zero-noise row gives the configuration means; $\Delta$ is the difference in mean PSNR.}
\label{sup:tab:coordinate-noise}
\centering\small
\setlength{\tabcolsep}{3pt}
\begin{tabular*}{\linewidth}{@{\extracolsep{\fill}}lccc@{}}
\toprule
$\sigma$ (px) & Original & Ours & $\Delta$ \\
\midrule
0 & $26.69\pm.08$ & $26.94\pm.02$ & $+0.25$ \\
0.5 & $25.93\pm.08$ & $25.89\pm.02$ & $-0.04$ \\
1 & $24.68\pm.07$ & $24.42\pm.01$ & $-0.26$ \\
2 & $22.82\pm.04$ & $22.59\pm.02$ & $-0.23$ \\
\bottomrule
\end{tabular*}
\end{table}

\paragraph{Noise during training and testing.}
We train both configurations for 10k steps with 1\px{} Gaussian noise on each cross-view key's projected position and use the same noise distribution during evaluation.
Our configuration still improves PSNR by $+0.41$\dB{} (every seed; \cref{sup:tab:noise-training}), compared with $+0.57$\dB{} without noise, and improves SSIM from .740 to .760 and LPIPS from .156 to .146.
Fine frequencies therefore remain beneficial when both training and evaluation include positional noise.

\begin{table}[t]
\captionsetup{skip=4pt}
\caption{\textbf{Matched training and test noise.} Full-test PSNR after 10k-step training. $\sigma$ is the standard deviation of the Gaussian projected-position jitter, applied during both training and evaluation. $\Delta$ is the difference in mean PSNR.}
\label{sup:tab:noise-training}
\centering\small
\setlength{\tabcolsep}{4pt}
\begin{tabular*}{\linewidth}{@{\extracolsep{\fill}}lccc@{}}
\toprule
$\sigma$ (px) & Original & Ours & $\Delta$ \\
\midrule
0 & $23.64\pm.02$ & $24.21\pm.06$ & $+0.57$ \\
1 & $23.32\pm.03$ & $23.73\pm.07$ & $+0.41$ \\
\bottomrule
\end{tabular*}
\end{table}

%% file: sec/supplement/s4_controls.tex
\section{Position controls and rotation interventions}
\label{sup:sec:controls}
This section collects the experiments that probe how the gain arises: controls on the projected positions used during training (RQ2), interventions on the rotations of trained models (RQ3), the frequency-range sweep, training with fine rotations only in Q/K or V/O, the strength of the fine bands across datasets, and the corresponding analyses for the depth models (RQ4).

\subsection{Projected-position controls}\label{sup:sec:position-controls}
The RQ2 controls (\cref{sec:rq2}) change only the projected key positions used by RoPE; same-view keys keep their grid positions, and tokens and feature channels are unchanged.
\emph{Snapping} moves each projected position to the center of the query-image patch that contains it, separately along $u$ and $v$; gradients pass through unchanged (a straight-through estimator~\cite{straight_through}), and the depth encoding and the predicted spread are kept.
\emph{Randomizing} keeps the patch that contains each projected position but replaces the offset within it with a uniformly random one, drawn independently for $u$ and $v$.
The same offset is used for all Gaussian mixture components and layers in a forward pass and is redrawn in the next pass.

\subsection{Frequency-range sweep}
\label{sup:sec:sweep}
For \cref{fig:sweep}, the eight WorldRoPE periods are spaced evenly on a log scale from 1182\px{} down to the finest period; for example, a finest period of 8\px{} gives 1182, 579, 284, 139, 68, 33, 16, and 8\px.
Each configuration is trained for 10k steps, using continuous or snapped positions in both training and evaluation.
\Cref{sup:tab:sweep} lists the plotted values, together with the original and our configurations from \cref{tab:rq2-coordinates} for reference.

\begin{table}[t]
\captionsetup{skip=4pt}
\caption{\textbf{Frequency-range sweep (\cref{fig:sweep}).} WorldRoPE, 10k steps, footprint attenuation off, full RealEstate10K test set. PSNR mean $\pm$ standard deviation over three seeds. Sweep rows use eight log-spaced periods from 1182\px{} to the listed finest period.}
\label{sup:tab:sweep}
\centering\small
\setlength{\tabcolsep}{4pt}
\begin{tabular*}{\linewidth}{@{\extracolsep{\fill}}lcc@{}}
\toprule
Configuration & Continuous & Snapped \\
\midrule
Original (3425--50\px) & $23.64\pm.02$ & $22.69\pm.04$ \\
Ours (1182--20, 8, 4\px) & $24.21\pm.06$ & $22.49\pm.05$ \\
\midrule
Sweep, finest 50\px & $23.57\pm.03$ & $22.63\pm.08$ \\
Sweep, finest 16\px & $23.97\pm.06$ & $22.47\pm.07$ \\
Sweep, finest 8\px & $24.13\pm.15$ & $22.50\pm.02$ \\
Sweep, finest 4\px & $24.16\pm.15$ & $22.21\pm.04$ \\
Sweep, finest 2\px & $24.25\pm.07$ & $22.54\pm.05$ \\
Sweep, finest 1\px & $24.19\pm.14$ & $21.80\pm.21$ \\
\bottomrule
\end{tabular*}
\end{table}

\subsection{Rotation removal}
\label{sup:sec:removal}
WorldRoPE~\cite{worldrope} encodes a key with an uncertain projected position by averaging its rotation over the predicted positions.
For a predicted Gaussian mixture with weights $w_m$, the average for a band with period $p$ along one image axis is~\cite{worldrope,mipnerf}
\begin{equation}
E_p=\sum_m w_m\,R_p(\mu_m)\,e^{-2\pi^2\sigma_m^2/p^2},
\label{sup:eq:mixture-rotation}
\end{equation}
where $\mu_m$ and $\sigma_m$ are the mean and standard deviation, in pixels, of the $m$-th component's projected position along that axis, and $R_p$ is the rotation of \cref{sup:eq:rotation}.
Its length is one for an exactly known position; spreading the predicted positions can attenuate it, more strongly for short periods.
The RQ3 intervention sets the angle of $E_p$ to zero and keeps its length; thus, no feature channel is removed and all other bands are unchanged.
It is applied separately to Q/K and V/O, and only to keys from other cameras.
For these keys, the band's query-side rotation is removed as well, making their relative rotation the identity while $|E_p|$ is kept.
\Cref{tab:rq3-paths} uses one 80k WorldRoPE model with our configuration on 100 RealEstate10K scenes with three targets each.

\paragraph{Other encodings and datasets.}
\Cref{sup:tab:family-rotations} repeats the intervention for the 80k checkpoints of the other encodings and for WorldRoPE on DL3DV and Objaverse.
RayRoPE shows the same pattern as WorldRoPE: removing the fine rotations costs much more through V/O than through Q/K ($-2.88$ vs.\ $-0.45$\dB), whereas the intermediate rotations matter more through Q/K.
URoPE does not show this asymmetry for its fine bands ($-0.81$ and $-0.80$\dB{} through Q/K and V/O).
On DL3DV the WorldRoPE pattern matches RealEstate10K.
On Objaverse, removing the fine rotations costs little, whereas removing the 20 and 45\px{} V/O rotations costs far more than on RealEstate10K, consistent with greater reliance on the intermediate bands for feature transfer when the fine bands are weak (\cref{sup:sec:position-strength}).
The difference for URoPE is discussed in \cref{sup:sec:family80k}.

\begin{table*}[t]
\captionsetup{skip=4pt}
\caption{\textbf{Rotation removal across NVS settings and encoding families.} Mean $\Delta$PSNR relative to each unmodified 80k checkpoint, removing only the selected cross-view rotations while retaining their magnitudes. Family comparisons use one trained model per encoding and 100 RealEstate10K scenes with three targets each; DL3DV uses 140 scenes with four targets each, and Objaverse uses 1000 objects with three targets each. WorldRoPE diagnostics disable footprint attenuation. Dashes denote unreported comparisons.}
\label{sup:tab:nvs-rotations}
\label{sup:tab:family-rotations}
\centering\small
\setlength{\tabcolsep}{4pt}
\begin{tabular*}{\textwidth}{@{\extracolsep{\fill}}lcrrcrr@{}}
\toprule
& \multicolumn{3}{c}{Finest rotations} & \multicolumn{3}{c}{Intermediate rotations} \\
\cmidrule(lr){2-4}\cmidrule(lr){5-7}
Encoding / evaluation & Periods (px) & Q/K & V/O & Periods (px) & Q/K & V/O \\
\midrule
WorldRoPE / RealEstate10K & 8, 4 & $-0.09$ & $-2.87$ & 45, 20 & $-5.31$ & $-3.15$ \\
RayRoPE / RealEstate10K & 8 & $-0.45$ & $-2.88$ & 42.3 & $-6.91$ & $-1.60$ \\
URoPE / RealEstate10K & 8, 4 & $-0.81$ & $-0.80$ & 31, 20 & $-3.18$ & $-3.38$ \\
\midrule
WorldRoPE / DL3DV, gap 10 & 8, 4 & $-0.15$ & $-4.00$ & 45, 20 & --- & --- \\
WorldRoPE / Objaverse & 8, 4 & $-0.06$ & $-0.25$ & 45, 20 & $-1.27$ & $-8.93$ \\
\bottomrule
\end{tabular*}
\end{table*}

\subsection{Training with fine rotations only in Q/K or V/O}
\label{sup:sec:path-retraining}
To complement the test-time interventions, we train variants in which the 8 and 4\px{} rotations are applied only in Q/K or only in V/O; in the other, they are removed as in \cref{sup:sec:removal}, during both training and testing.
The V/O-only variant matches the full configuration (24.21\dB), whereas the Q/K-only variant is lower in every seed (23.92\dB; \cref{sup:tab:path-retraining}) and close to the redistributed coarse periods alone (23.86\dB; \cref{sup:sec:factorial}).
The fine rotations thus contribute mainly through feature transfer, consistent with the test-time interventions.

\input{tables/sup_path_retraining}

\subsection{Fine-frequency strength across datasets}
\label{sup:sec:position-strength}
Removing the fine rotations costs little on Objaverse (\cref{sup:sec:removal}).
To see why, recall that WorldRoPE averages each key's rotation over its predicted positions (\cref{sup:eq:mixture-rotation}).
If these positions spread over a large part of a band's period, rotations pointing in different directions cancel, and the band carries almost no positional signal.
We measure how much of each band survives this averaging by the length $|E_p|$: it is 1 when the position is known exactly and approaches 0 when the band is averaged out.
\Cref{sup:tab:expected-magnitudes} reports this strength for each band together with the predicted position spread $s$ (the root mean square of the standard deviations along the two image axes), using target-image queries and input-image keys whose predicted positions land inside the target image.

On RealEstate10K and DL3DV at a 10-frame gap, the predicted spread is about one pixel, and the 4 and 8\px{} bands keep most of their strength (0.6--0.9).
On Objaverse, the predicted positions spread over about 20\px; the 4 and 8\px{} bands are averaged out almost completely, whereas the 20 and 45\px{} bands keep about half and most of their strength (.48 and .85).
Averaging thus strongly attenuates the fine-frequency positional signal on Objaverse, consistent with the small effect of removing these rotations (\cref{sup:sec:removal}).
At a 50-frame gap on DL3DV, the spread (6.6\px) lies in between, but the fine bands are already largely averaged out, consistent with the smaller gain than at a 10-frame gap (\cref{sup:sec:rayrope-views}).

A likely cause of the broad predictions on Objaverse is the wide separation between views: our renders place eight cameras around each object; each target is thus on average 57$^\circ$ (range 26--77$^\circ$) from its nearest input view, whereas RealEstate10K views are typically a few degrees apart.

\begin{table}[t]
\captionsetup{skip=4pt}
\caption{\textbf{Fine-frequency strength and predicted position spread.} Band columns give the strength $|E_p|$ that survives averaging over the predicted positions (1: unattenuated; 0: averaged out), as the median over keys in the last three layers (geometric mean of the $u$ and $v$ axes). $s$ is the median predicted position spread in the last layer. Measurements use one trained model per setting, 200 RealEstate10K scenes, 140 DL3DV scenes, and 200 Objaverse objects (foreground keys only), with footprint attenuation off during recording.}
\label{sup:tab:expected-magnitudes}
\centering\small
\setlength{\tabcolsep}{3pt}
\begin{tabular*}{\linewidth}{@{\extracolsep{\fill}}lrrrrr@{}}
\toprule
Evaluation set & 4\px & 8\px & 20\px & 45\px & $s$ (px) \\
\midrule
RealEstate10K & .659 & .863 & .963 & .990 & 1.24 \\
DL3DV, gap 10 & .615 & .856 & .964 & .990 & 1.17 \\
DL3DV, gap 50 & .003 & .149 & .622 & .859 & 6.60 \\
Objaverse & .000 & .022 & .484 & .853 & 20.51 \\
\bottomrule
\end{tabular*}

\end{table}

\subsection{Depth models}
\label{sup:sec:depth-analyses}
\paragraph{UniMatch.}
Removing the 8 and 4\px{} V/O rotations of the trained UniMatch model with our configuration raises AbsRel by only 1--7\%, whereas removing the 20 and 45\px{} V/O rotations raises it by 65--245\% (\cref{sup:tab:unimatch-rotations}).
UniMatch thus relies on positional rotations, but little on the finest ones.
A likely reason is that its plane-sweep readout already evaluates continuous cross-view positions after attention (\cref{sup:sec:protocols}).

\paragraph{LVSM-depth.}
To test whether the gain in depth estimation uses positions between patch centers, we apply the snapping of \cref{sup:sec:position-controls} only at test time and only to the selected bands of the trained models (\cref{sup:tab:depth-snap}).
For our configuration, snapping only the 8 and 4\px{} bands removes the gain on the real-image subsets: SUN3D returns to the original level (.158) and RGB-D becomes slightly worse (.135 vs.\ .130).
On Scenes11, which is synthetic with exact poses, it removes about two thirds of the gain, and snapping the 20 and 45\px{} bands costs a similar amount.
On the real-image subsets, snapping the 20 and 45\px{} bands changes AbsRel by at most .004.
Snapping all bands of the original configuration changes its error by at most .016; the original configuration is thus less sensitive to snapping than ours, consistent with greater use of within-patch positions by our configuration.

\input{tables/sup_unimatch_interventions}
\begin{table}[t]
\captionsetup{skip=4pt}
\caption{\textbf{Test-time snapping in LVSM-depth.} AbsRel (lower is better), mean over three training seeds, all test pairs, footprint attenuation off. Cross-view key positions of the listed bands are snapped to patch centers; the trained models are unchanged.}
\label{sup:tab:depth-snap}
\centering\small
\setlength{\tabcolsep}{3pt}
\begin{tabular*}{\linewidth}{@{\extracolsep{\fill}}llccc@{}}
\toprule
Frequencies & Snapped bands & Scenes11 & SUN3D & RGB-D \\
\midrule
Original & none & .173 & .158 & .130 \\
Original & all & .189 & .162 & .131 \\
\midrule
Ours & none & .119 & .135 & .117 \\
Ours & 8, 4\px & .155 & .158 & .135 \\
Ours & 20, 45\px & .151 & .139 & .119 \\
Ours & all & .182 & .168 & .137 \\
\bottomrule
\end{tabular*}
\end{table}

%% file: tables/sup_path_retraining.tex
\begin{table}[t]
\captionsetup{skip=4pt}
\caption{\textbf{Training with fine rotations only in Q/K or V/O.} WorldRoPE, 10k steps, footprint attenuation off, full RealEstate10K test set. PSNR values are means $\pm$ sample standard deviations over three training seeds; SSIM and LPIPS are means; $\Delta$ is the difference in mean PSNR from our full configuration.}
\label{sup:tab:path-retraining}
\centering\small
\setlength{\tabcolsep}{3pt}
\begin{tabular*}{\linewidth}{@{\extracolsep{\fill}}lcccc@{}}
\toprule
Configuration & PSNR$\uparrow$ & SSIM$\uparrow$ & LPIPS$\downarrow$ & $\Delta$ \\
\midrule
Original & $23.64\pm.02$ & .7535 & .1474 & $-0.57$ \\
Ours (Q/K and V/O) & $24.21\pm.06$ & .7783 & .1395 & --- \\
Ours, V/O only & $24.21\pm.04$ & .7788 & .1389 & $0.00$ \\
Ours, Q/K only & $23.92\pm.13$ & .7663 & .1453 & $-0.29$ \\
\bottomrule
\end{tabular*}
\end{table}

%% file: tables/sup_unimatch_interventions.tex
\begin{table}[t]
\captionsetup{skip=4pt}
\caption{\textbf{Rotation removal in UniMatch.} Relative change in mean AbsRel (\%) after magnitude-preserving removal of the selected rotations. Positive values indicate higher error. We use one trained checkpoint and evaluate all test pairs. These are fixed-checkpoint effects, not variation over training seeds.}
\label{sup:tab:unimatch-rotations}
\centering\small
\setlength{\tabcolsep}{3pt}
\begin{tabular*}{\linewidth}{@{\extracolsep{\fill}}lrrrr@{}}
\toprule
& \multicolumn{2}{c}{8, 4\px} & \multicolumn{2}{c}{20, 45\px} \\
\cmidrule(lr){2-3}\cmidrule(lr){4-5}
Subset & Q/K & V/O & Q/K & V/O \\
\midrule
Scenes11 & $+0.65$ & $+6.53$ & $+14.13$ & $+244.97$ \\
SUN3D & $-0.04$ & $+1.68$ & $+7.85$ & $+65.07$ \\
RGB-D & $-0.01$ & $+1.32$ & $+16.24$ & $+141.65$ \\
\bottomrule
\end{tabular*}

\end{table}

%% file: sec/supplement/s5_uncertainty.tex
\section{Predicted positional uncertainty}
\label{sup:sec:geometry-analyses}
Our experiments show that the benefit of fine bands depends on positional precision (\cref{sup:sec:geometric-error,sup:sec:position-strength}).
This section examines the converse: how the predicted positions change when fine bands are available, and where in the image the gain occurs.
We use the 80k models of WorldRoPE and RayRoPE on RealEstate10K.

\subsection{Predicted position distributions}
\label{sup:sec:position-spread}
Both WorldRoPE and RayRoPE predict, for every key, a distribution over its position in the other image: WorldRoPE as a Gaussian mixture over depths, RayRoPE as an interval in log-depth along the ray.
\Cref{sup:tab:spread} compares the spread of these predictions, projected into the target image, between the two configurations (last layer, 200 RealEstate10K test scenes).
For WorldRoPE, the spread is $s$ as in \cref{sup:sec:position-strength}; for RayRoPE, whose positions lie along the projected interval, it is the interval length divided by $\sqrt{12}$, the standard deviation of a uniform distribution over it.
With our configuration, both encodings predict narrower distributions, although the spread is never supervised: from 1.76 to 1.22\px{} for WorldRoPE and from 1.70 to 0.08\px{} for RayRoPE.
The predicted positions themselves change little; the mean positions of the two WorldRoPE configurations differ by less than half a pixel, and the RayRoPE interval centers move about 0.2\px{} closer to the WorldRoPE predictions, used as a reference in the absence of ground-truth positions (median distance .56 to .33\px).
The change is thus mainly in how certain the model is about each position, rather than where it places it.

\begin{figure}[t]
\centering
\includegraphics[width=\linewidth]{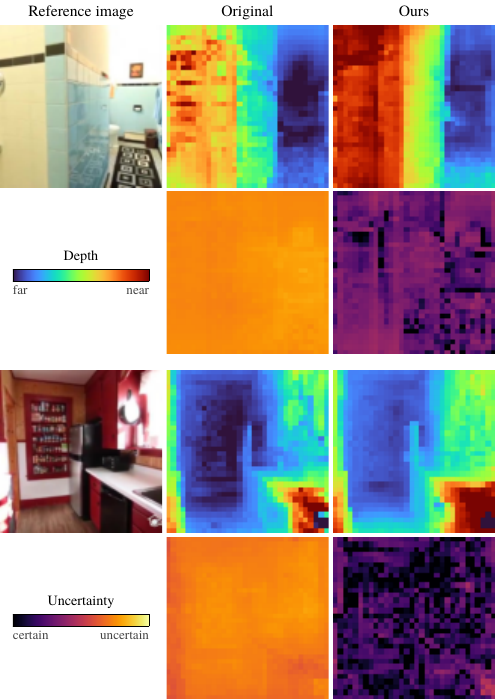}
\caption{\textbf{Depth and uncertainty predicted by RayRoPE.} Last-layer prediction for each input-image token, two examples. Upper row of each example: depth, shown as inverse depth with a shared color range. Lower row: uncertainty, the half-width of the predicted log-depth interval (log scale, 0.003--3). With our configuration, planar surfaces receive smooth depth instead of following the image texture, and the predicted intervals are much narrower.}
\label{sup:fig:depth-examples}
\end{figure}

\Cref{sup:fig:depth-examples} shows two examples of the depth that RayRoPE predicts for each token of an input image, together with its uncertainty.
With the original configuration, the predicted depth on planar surfaces, such as the tiled wall and the kitchen walls, follows the image texture, and the uncertainty is uniformly high. With our configuration, the depth is smooth within each surface, and the uncertainty is much lower almost everywhere, consistent with \cref{sup:tab:spread}.
Across the 200 scenes, our configuration yields a lower median log-depth gradient on tokens outside the 20\% with the strongest image edges in 70\% of the (scene, input image) pairs.

\paragraph{Interpretation.}
For a single Gaussian component, a positional spread of $\sigma$ shrinks the strength of a band with period $p$ by $e^{-2\pi^2\sigma^2/p^2}$ (\cref{sup:eq:mixture-rotation}). For the 4\px{} band, this factor falls below one half already at $\sigma\approx0.75\px$, whereas coarse bands are much less affected by a spread of a pixel or two.
A model that relies on the fine bands thus benefits from precise position predictions, which offers a natural explanation for the narrower distributions observed with our configuration.

\begin{table}[t]
\captionsetup{skip=4pt}
\caption{\textbf{Spread of the predicted positions.} Median spread in pixels of each input-image key's predicted position, projected into the target image (definition in \cref{sup:sec:position-spread}). Mean $\pm$ standard deviation over three training seeds.}
\label{sup:tab:spread}
\label{sup:tab:rayrope-spread}
\label{sup:tab:worldrope-spread}
\centering\small
\setlength{\tabcolsep}{4pt}
\begin{tabular*}{\linewidth}{@{\extracolsep{\fill}}lcc@{}}
\toprule
Encoding & Original & Ours \\
\midrule
WorldRoPE & $1.76\pm.11$ & $1.22\pm.18$ \\
RayRoPE & $1.70\pm.04$ & $0.08\pm.01$ \\
\bottomrule
\end{tabular*}
\end{table}

\subsection{Gain versus predicted position spread}
\label{sup:sec:gain-uncertainty}
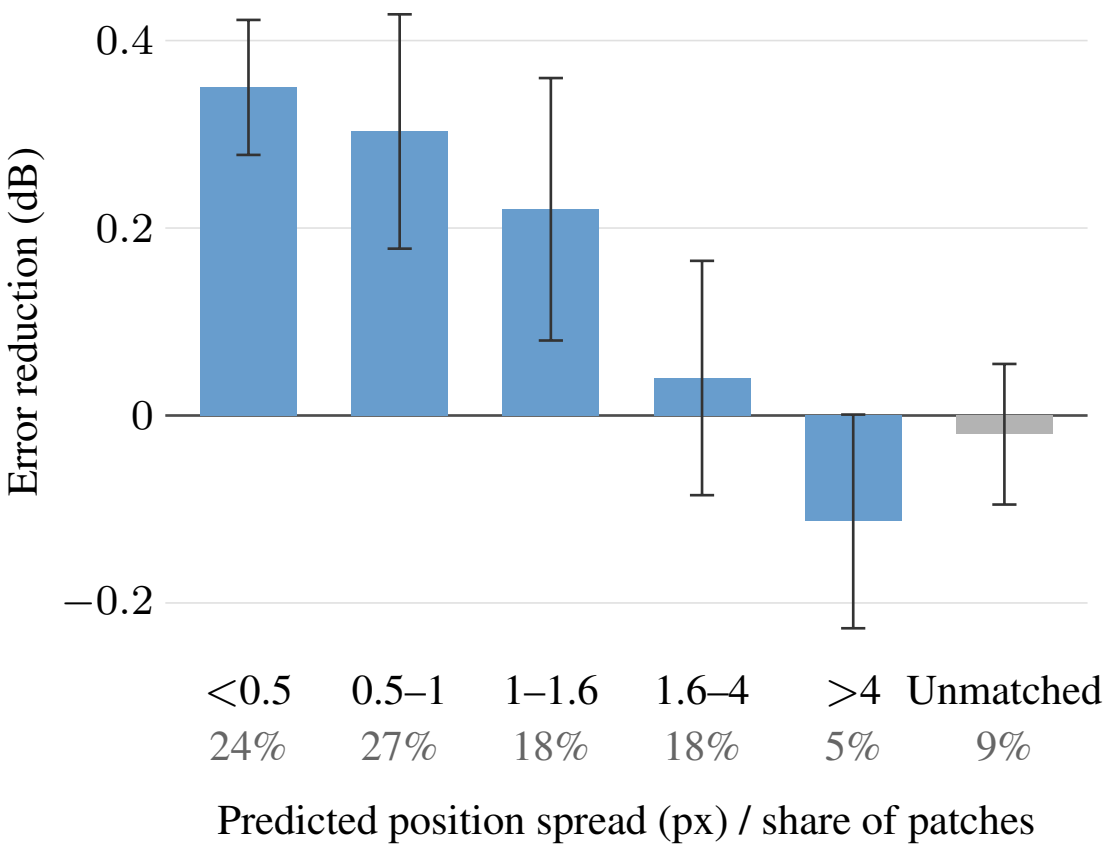
\begin{figure}[t]
\centering
\input{fig/supp_gain_spread/figure}
\caption{\textbf{Gain versus predicted position spread.} WorldRoPE, original vs.\ ours, evaluated on identical groups of target patches. Bars show the reduction of reconstruction MSE (dB), averaged over three training seeds; error bars show the standard deviation over seeds. The percentage below each group is its share of patches.}
\label{sup:fig:gain-uncertainty}
\end{figure}

We next ask where in the image the gain occurs.
We group the $8\times8$ patches of each target image by the smallest predicted spread among the input-image keys whose projected mean falls inside the patch.
Patches into which no projected key mean falls are labeled unmatched.
The groups are defined once with a single WorldRoPE model with our configuration and kept fixed, so that both configurations are compared on exactly the same patches.
For each group we report the reduction of the total reconstruction MSE, in dB, over 200 RealEstate10K scenes with three targets each (\cref{sup:fig:gain-uncertainty}).

About half of the patches (51\%) have a predicted spread below 1\px, and there the gain is largest ($+0.35$ and $+0.30$\dB{} for spreads below 0.5\px{} and 0.5--1\px) and positive for every seed.
The gain decreases as the spread grows, is close to zero between 1.6 and 4\px, and is slightly negative above 4\px, where the predicted spread is comparable to or larger than the fine periods.
Patches receiving no projected key mean show little average gain.
Gains are thus larger for patches associated with smaller predicted spreads; \cref{sup:sec:geometric-error} complements this association with controlled perturbations of the positions.

%% file: fig/supp_gain_spread/figure.tex
\begingroup
\footnotesize
\begin{tikzpicture}[x=1.0cm, y=6.2cm]
  \foreach \y/\l in {-0.2/$-0.2$, 0/$0$, 0.2/$0.2$, 0.4/$0.4$} {
    \draw[black!12, line width=.3pt] (-0.55,\y) -- (5.55,\y);
    \node[anchor=east, inner sep=2pt] at (-0.55,\y) {\l};
  }
  \draw[black!70, line width=.5pt] (-0.55,0) -- (5.55,0);
  \node[rotate=90, anchor=south] at (-1.25,0.1) {Error reduction (dB)};
  \foreach \x/\m/\s in {0/0.350/0.072, 1/0.303/0.125, 2/0.220/0.140, 3/0.040/0.125, 4/-0.113/0.114} {
    \fill[cvprblue!75] (\x-0.32,0) rectangle (\x+0.32,\m);
    \draw[black!80, line width=.5pt] (\x,\m-\s) -- (\x,\m+\s) (\x-0.08,\m-\s) -- (\x+0.08,\m-\s) (\x-0.08,\m+\s) -- (\x+0.08,\m+\s);
  }
  \fill[black!30] (5-0.32,0) rectangle (5+0.32,-0.020);
  \draw[black!80, line width=.5pt] (5,-0.095) -- (5,0.055) (4.92,-0.095) -- (5.08,-0.095) (4.92,0.055) -- (5.08,0.055);
  \foreach \x/\b/\p in {0/{$<$0.5}/24, 1/0.5--1/27, 2/1--1.6/18, 3/1.6--4/18, 4/{$>$4}/5, 5/Unmatched/9} {
    \node[anchor=north, inner sep=1pt] at (\x,-0.27) {\b};
    \node[anchor=north, inner sep=1pt, text=black!60] at (\x,-0.33) {\p\%};
  }
  \node[anchor=north] at (2.5,-0.40) {Predicted position spread (px) / share of patches};
\end{tikzpicture}
\endgroup

%% file: sec/supplement/s6_protocols.tex
\section{Training and evaluation protocols}
\label{sup:sec:protocols}
Our protocols follow prior work.
For novel view synthesis, we use the model, data, 80k-step training schedule, and evaluation of the WorldRoPE benchmark~\cite{worldrope}, which builds on LVSM~\cite{lvsm}, including its Objaverse protocol; the multi-view and DL3DV test splits follow RayRoPE~\cite{rayrope}.
Controls and ablations use a shortened 10k-step schedule, and the main comparisons use the full 80k-step schedule (\cref{sec:results,sup:sec:generalization}).
For two-view depth estimation, we follow the UniMatch training and evaluation protocol on DeMoN~\cite{unimatch,demon} and apply the same protocol to the LVSM-depth model.

\subsection{Novel view synthesis}
\paragraph{Architecture and training.}
The NVS model is a decoder-only LVSM-style transformer~\cite{lvsm} with about 25M parameters: six layers, width 768, 16 attention heads of dimension 48, and feed-forward width 1024.
It uses 8\px{} patches and $256\times256$ images, giving $32\times32$ tokens per view.
Each training example has two input views and one target image.
The loss is pixel MSE plus a VGG perceptual term~\cite{vgg} with weight 0.5, and the learning rate is $4\times10^{-4}$.
The 80k-step schedule uses batch size 16 and 2500 warm-up steps; the 10k-step controls use batch size 8 and 1250 warm-up steps.
RealEstate10K camera poses keep their dataset scale, without per-scene normalization.

\paragraph{Evaluation and seeds.}
The full RealEstate10K~\cite{stereomag} test set has 6,474 scenes, each with two input views and three target views.
Following the released evaluation code of WorldRoPE and RayRoPE~\cite{worldrope,rayrope}, PSNR is computed per scene from the MSE pooled over its targets and then averaged over scenes; SSIM~\cite{ssim} and LPIPS~\cite{lpips} are averaged over all targets.
Each configuration is trained with three seeds; $\pm$ values give the standard deviation over seeds unless stated otherwise.
Interventions and analyses use smaller subsets, stated where they are used.

\paragraph{Other encodings and datasets.}
RayRoPE~\cite{rayrope}, URoPE~\cite{urope}, and PRoPE~\cite{prope} use the same model and schedules.
DL3DV~\cite{dl3dv} is evaluated with the RealEstate10K-trained models, without further training, at 10- and 50-frame gaps.
Objaverse~\cite{objaverse} models are trained for 80k steps with one seed per configuration.

\paragraph{Footprint attenuation in each comparison.}
WorldRoPE's footprint attenuation is set as follows; it only exists in WorldRoPE-based models.
\begin{itemize}[leftmargin=*,itemsep=0pt,topsep=2pt]
\item \emph{Off in both configurations:} the primary RealEstate10K comparison, all 10k-step controls, DL3DV, LVSM-depth, and all diagnostics and interventions in this appendix.
\item \emph{On for Original, off for Ours} (default WorldRoPE setting vs.\ ours): Objaverse, the UniMatch comparison in \cref{tab:rq4-applicability-wide}, and \cref{fig:main80k}.
\item \emph{All four combinations:} \cref{tab:rq1-performance}(a).
\end{itemize}

\subsection{Two-view depth estimation}
\paragraph{Shared data and optimization.}
Both depth models train on the DeMoN~\cite{demon} mixture of Scenes11, SUN3D~\cite{sun3d}, and RGB-D~\cite{rgbdslam} for 50k steps with batch size 16, using the UniMatch data pipeline~\cite{unimatch} and $224\times288$ training crops.
Training uses AdamW~\cite{adamw} (learning rate $4\times10^{-4}$, weight decay $10^{-4}$), a OneCycle schedule~\cite{onecycle} with 5\% warm-up, and gradient clipping at 1.
The loss combines inverse-depth L1 and gradient terms, each with weight 20.
Each configuration is trained with three seeds.

\paragraph{UniMatch.}
Following the UniMatch setup of WorldRoPE~\cite{worldrope}, we use the single-scale GMDepth model of UniMatch~\cite{unimatch} with six transformer layers, 144 channels, and three heads, without the refinement stage.
WorldRoPE, with the original or our frequencies, is inserted into cross-view attention; same-view attention keeps UniMatch's shifted windows.
After attention, UniMatch tests 64 candidate depths between 0.5 and 10\,m: for each candidate it projects the pixel into the other image, samples that image's features at the projected sub-pixel position, and predicts depth from the matching scores.
Continuous cross-view positions are therefore also used outside attention.

\paragraph{LVSM-depth.}
This direct-regression model has six layers, width 384, eight heads, feed-forward width 512, and about 6.2M parameters.
It jointly attends over the patch tokens of both input images, which receive RGB and camera-ray features.
A linear head maps each token of the first image to an $8\times8$ patch of inverse depth corresponding to depths of 0.5--10\,m.
There is no plane sweep or cost volume.
The model uses the WorldRoPE operator with its depth initialization adapted to this depth range.

\paragraph{Depth evaluation.}
Inference uses $240\times320$ inputs, and predictions are resized to the $480\times640$ ground truth.
Valid pixels are those with ground-truth depth between 0.5 and 10\,m.
AbsRel is the mean of $|\hat d-d|/d$ over valid pixels, computed per test pair and then averaged over pairs, without scale alignment.
Scenes11 has 256 test pairs; SUN3D and RGB-D have 160 each.

%% file: sec/supplement/s8_grid.tex
\section{Grid equivalence of rotary periods}
\label{sup:sec:rotations}
This section gives the full rotation behind \cref{fig:rope-rotation}, which plots only the cosine.
Along one image axis, a rotary band with period $p$ rotates each pair of feature channels by the angle $2\pi\Delta_x/p$ at offset $\Delta_x$, with coefficients
\begin{equation}
R_p(\Delta_x)=\cos\frac{2\pi\Delta_x}{p}+i\,\sin\frac{2\pi\Delta_x}{p}.
\label{sup:eq:rotation}
\end{equation}
On the patch grid, $\Delta_x=nP$ with integer $n$ and $P=8\px$.
Two bands give the same rotation at every grid offset when their numbers of turns per patch, $P/p$, differ by an integer.
The 9\px{} band turns $8/9$ of a turn per patch, which equals $-1/9$ of a turn; hence,
\begin{equation}
R_{9}(nP)=R_{-72}(nP)\qquad\text{for every integer } n,
\label{sup:eq:nine-alias}
\end{equation}
where the negative period denotes a 72\px{} band rotating in the opposite direction.
\cref{fig:rope-rotation} plots only the cosine, which is unchanged when the angle changes sign; its middle panel therefore matches the 9\px{} band with a 72\px{} band without showing that the rotation is reversed, which the sine reveals.
In general, every band is equivalent on the grid to one whose period is at least $2P=16\px$ in magnitude, possibly rotating in the opposite direction~\cite{shannon_sampling}.
The patch harmonics, $p=P/h$ (8 and 4\px), turn a whole number of times per patch and are therefore the identity at every grid offset.

Between patch centers, $\Delta_x=nP+r$ with $0<r<P$, these equivalences generally no longer hold: two bands that agree on the grid accumulate different rotations over the remainder $r$.
For a patch harmonic, the rotation depends only on $r$; it therefore varies within a patch while remaining the identity at patch centers.